\documentclass[acmsmall,screen]{acmart}
\AtBeginDocument{%
  }

\setcopyright{acmlicensed}
\copyrightyear{2026}
\acmYear{2026}
\acmDOI{XXXXXXX.XXXXXXX}
\acmJournal{TIST}

\usepackage{xurl}
\usepackage{tabularx}
\usepackage{ragged2e}
\newcolumntype{P}[1]{>{\RaggedRight\arraybackslash}p{#1}}
\usepackage{mathtools}
\usepackage{tikz}
\usetikzlibrary{calc,fit}
\usepackage{xspace}
\usepackage{multirow}
\usepackage{enumitem}

\definecolor{darkblue}{rgb}{0, 0, 0.5}
\hypersetup{colorlinks=true, citecolor=darkblue, linkcolor=darkblue, urlcolor=darkblue}

\setlist[itemize]{leftmargin=20pt}
\definecolor{hidden-blue}{RGB}{194,232,247}
\definecolor{hidden-black}{RGB}{20,68,106}
\definecolor{hidden-draw}{RGB}{20,68,106}
\definecolor{hidden-pink}{RGB}{255,245,247}

\begin{document}

\title{A Data-Centric Perspective on the Lifecycle of Large Language Models}

\author{Jun Rao}
\authornote{Work done during an internship at Huawei.}
\author{Xuebo Liu}
\email{liuxuebo@hit.edu.cn}
\authornote{For correspondence, please contact Xuebo Liu and Xiaojun Meng.}
\author{Haotian Yan}
\author{Junjie Shen}
\author{Haosi Mo}
\author{Yanghaopeng Dong}
\author{Zihao Yan}
\author{Ziyi Wang}
\author{Zhilin Li}
\affiliation{%
  \institution{Institute of Computing and Intelligence, Harbin Institute of Technology, Shenzhen}
  \city{Shenzhen}
  \country{China}
}

\author{Xiaojun Meng}
\authornotemark[2]
\author{Zixiong Yu}
\author{Liqun Deng}
\author{Jiansheng Wei}
\affiliation{%
  \institution{Huawei Large Model Data Technology Lab}
  \city{Shenzhen}
  \country{China}
}
\email{xiaojun.meng@huawei.com}

\author{Yunhe Wang}
\affiliation{%
  \institution{Huawei Noah's Ark Lab}
  \city{Beijing}
  \country{China}
}

\author{Min Zhang}
\affiliation{%
  \institution{Institute of Computing and Intelligence, Harbin Institute of Technology, Shenzhen}
  \city{Shenzhen}
  \country{China}
}

\renewcommand{\shortauthors}{Rao et al.}

\begin{abstract}
Data decisions shape every stage of large language model (LLM) development, from pretraining corpora to the external context retrieved during inference. This survey organizes data-centric LLM research around three operational questions: what data resources or environments are available, how examples are created or selected, and how the model consumes them. These questions define a three-tier framework comprising \emph{Data Substrates}, \emph{Data Creation and Selection}, and \emph{Data Ingestion Strategies}. We apply this framework across pretraining, post-training, reasoning, safety, and agentic systems, clarifying boundary distinctions such as subset selection versus training-time sampling and dataset construction versus query-time retrieval. Synthesizing the literature reveals four recurring shifts: data utility is increasingly model-conditional rather than static; automated synthesis relocates human expertise from instance-level annotation to task specification and verification; agentic workflows expand data substrates from static trajectories to executable environments; and data optimization extends beyond parameter training into adaptive inference-time retrieval and candidate selection. Source-linked decision matrices summarize applicability conditions, trade-offs, and failure modes across each tier, providing a structured reference for comparing data interventions and designing end-to-end LLM pipelines. The accompanying repository is available at \url{https://github.com/raojay7/Awesome-LLMs-Data-AI}.
\end{abstract}

\ccsdesc[500]{Computing methodologies~Natural language processing}
\ccsdesc[500]{Computing methodologies~Machine learning}
\ccsdesc[300]{Information systems~Data management systems}
\ccsdesc[300]{General and reference~Surveys and overviews}

\keywords{Large Language Models, Data-Centric AI, Data Lifecycle, Synthetic Data, Data Curation, Data Selection, Pretraining, Post-Training, Reasoning, LLM Agents, Survey}

\maketitle
\section{Introduction}
Progress in large language models (LLMs) is no longer driven solely by architectural innovation or computational scale~\citep{DBLP:conf/nips/VaswaniSPUJGKP17,bloom}. As the Transformer backbone has standardized across frontier systems~\citep{deepseekv2,deepseekv3}, capability differences increasingly reflect how training data are curated, transformed, and scheduled~\citep{flan2021}. While extensive research has advanced our understanding of model architectures~\citep{xiong2020layer,yu2026branch} and training dynamics~\citep{malladi2023kernel,yu2025divergence}, data engineering remains comparatively less systematized despite advances in automated data construction~\citep{alpaca-gpt4}. This survey examines how collecting, constructing, selecting, and consuming data shape LLM capabilities across the full lifecycle~\citep{supernli,zhou2023lima,anonymous2024alpagasus,rao2025data}.

\begin{figure}[tbp]
    \centering
    \includegraphics[width=0.9\linewidth]{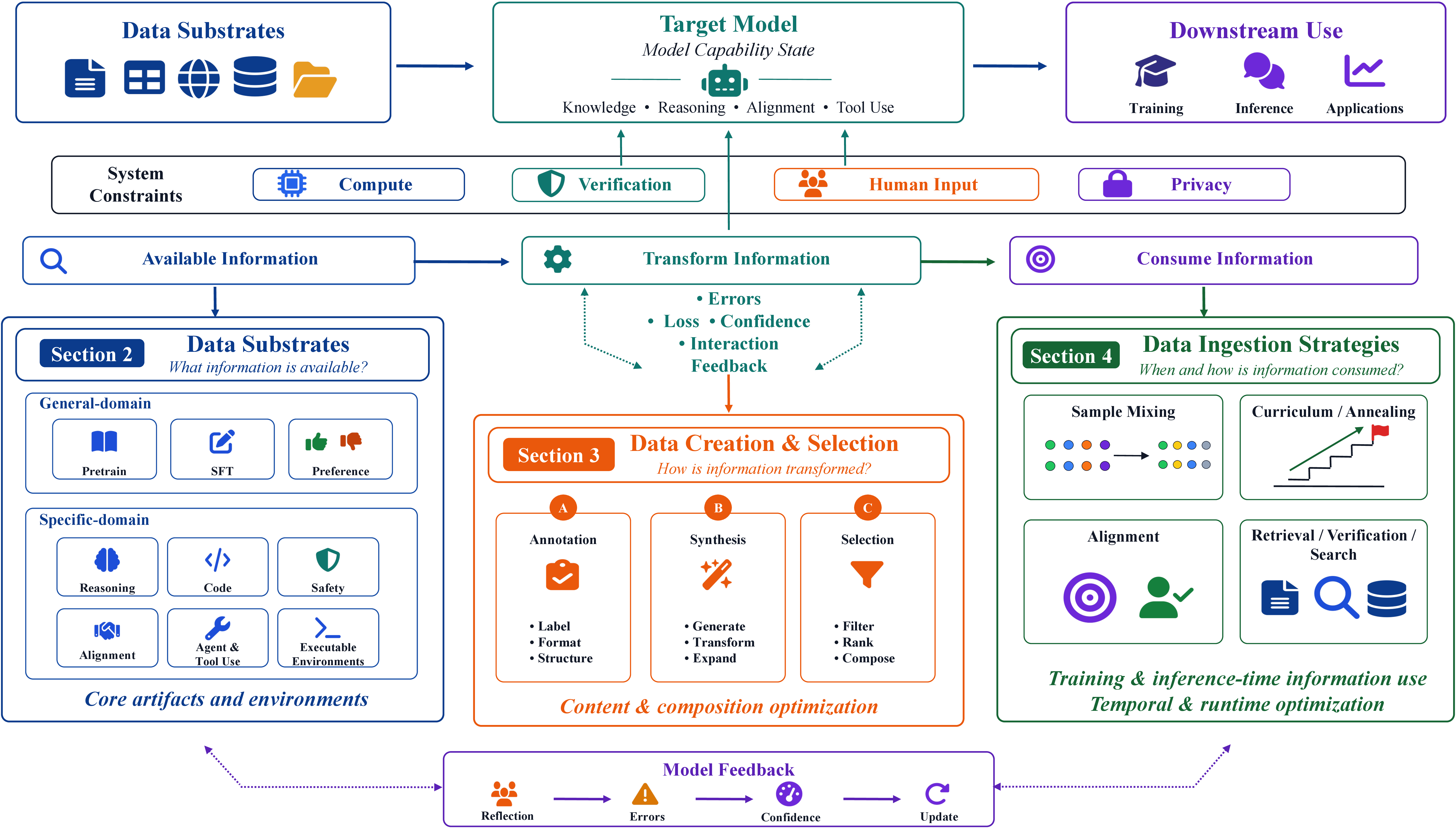}
    \caption{Operational view of the LLM data lifecycle. Data Substrates define the information-bearing artifacts and environments available to the model; Data Creation and Selection transforms their content and composition; and Data Ingestion Strategies govern when and how information is consumed during training and inference. Model feedback (including errors, confidence, and interaction outcomes) guides subsequent creation, selection, and scheduling, forming an iterative data--model lifecycle.}
    \Description{Block diagram illustrating the three-tier iterative LLM data lifecycle: Data Substrates, Data Creation and Selection, and Data Ingestion Strategies, linked by model feedback loops.}
    \label{fig:introduction}
\end{figure}

From a data-centric perspective, every stage of LLM development hinges on three operational questions: what data resources or environments are available, how examples are created or selected, and how the model consumes them. Because model feedback (such as errors, uncertainty, and interaction outcomes) can inform subsequent generation and filtering~\citep{rao-etal-2025-apt}, separating these three decisions provides a clear analytical framework across training and inference (Figure~\ref{fig:introduction}).

\paragraph{Comparison with Existing Surveys}
Existing surveys cover distinct subsets of the LLM data literature. Data-centric AI surveys review general data development and maintenance~\citep{zha2023datacentric}; data-selection surveys systematize criteria and algorithms for identifying effective language-model training subsets~\citep{albalak2024dataselection}; and synthetic-data surveys organize generation, augmentation, curation, and evaluation pipelines across multiple training stages~\citep{liu2024syntheticbestpractices,long2024llmsynthetic,wang2024datasynthesissurvey,zhou2025llmdata}. Broader LLM--data surveys further address data processing, storage, serving, retrieval, and agentic workflows~\citep{zhao2026llmsurvey}, while auditing frameworks organize intrinsic quality and trustworthiness metrics for synthetic data across modalities~\citep{zhang2026dataauditor}. In parallel, agent surveys provide detailed taxonomies of tool learning~\citep{hu2026agentictooluse}, agentic reasoning~\citep{wei2026agenticreasoning}, trajectory generation, and environment engineering~\citep{li2026agenticenvironment}.

Whereas prior work organizes the literature primarily by training stage, methodological family, data-management function, or agent capability, our survey adopts an operational axis defined by the object and transformation being modified: what data or environment is available, what changes the retained examples, and how those examples are consumed. In agent learning, for instance, a stored trajectory is a resource, generating or filtering trajectories transforms the data, and choosing which trajectories enter each update governs consumption. The same distinction separates pruning a dataset from reweighting sampling probabilities within an unchanged corpus, allowing practitioners to compare data interventions consistently across pretraining, post-training, and inference (Table~\ref{tab:survey_comparison}).

\begin{table*}[h]
\centering
\caption{\textbf{Positioning of representative surveys by primary analytical scope and organizing principle.} The comparison reflects each survey's central organizing focus, highlighting our explicit separation among data-bearing artifacts, content/membership transformations, and temporal or runtime consumption strategies.}
\label{tab:survey_comparison}
\footnotesize
\setlength{\tabcolsep}{3pt}
\renewcommand{\arraystretch}{1.2}
\begin{tabular}{@{}>{\raggedright\arraybackslash}p{.19\textwidth}>{\centering\arraybackslash}p{.045\textwidth}>{\raggedright\arraybackslash}p{.155\textwidth}>{\raggedright\arraybackslash}p{.175\textwidth}>{\centering\arraybackslash}p{.09\textwidth}>{\centering\arraybackslash}p{.09\textwidth}>{\centering\arraybackslash}p{.125\textwidth}@{}}
\toprule
\textbf{Survey} & \textbf{Year} & \textbf{Primary scope} & \textbf{Organizing principle} & \textbf{Cross-stage data} & \textbf{Executable agent data} & \textbf{Artifact / transformation / ingestion split} \\
\midrule
Data-Centric AI~\citep{zha2023datacentric} & 2023 & General data-centric AI & Data-centric workflow & Partial & No & No \\
Data Selection for LMs~\citep{albalak2024dataselection} & 2024 & Data selection & Selection mechanisms/signals & Partial & No & No \\
LLM-Driven Synthetic Generation~\citep{long2024llmsynthetic} & 2024 & Synthetic generation and curation & Generation workflow & Partial & Limited & No \\
Data Synthesis \& Augmentation~\citep{wang2024datasynthesissurvey} & 2024 & Synthetic data across LLM stages & Training lifecycle & Yes & Limited & No \\
Survey of LLM DATA~\citep{zhou2025llmdata} & 2025 & Data processing, storage, and serving & Data-management functions & Yes & Yes & No \\
Agentic Tool Use in LLMs~\citep{hu2026agentictooluse} & 2026 & Tool-using agents & Methodological evolution & Partial & Yes & No \\
Agentic Environment Engineering~\citep{li2026agenticenvironment} & 2026 & Agent environments & Environment lifecycle & Partial & Yes & No \\
The LLM Data Auditor~\citep{zhang2026dataauditor} & 2026 & Data evaluation & Metric/auditing dimensions & Partial & Partial & No \\
\midrule
\textbf{Ours} & \textbf{2026} & LLM data lifecycle & Object and operation being changed & Yes & Yes & Yes \\
\bottomrule
\end{tabular}
\end{table*}

\paragraph{Survey Scope and Methodology}
This survey reviews representative data-centric LLM research through June 2026, supplemented by selected recent studies published or released through December 2026, encompassing peer-reviewed papers, technical reports, and dataset or environment documentation.
Literature was gathered via Google Scholar, DBLP, and the ACM Digital Library, supplemented by backward and forward citation tracing and four thematic OpenAlex queries spanning resources, construction, selection, and consumption. We prioritized peer-reviewed publications with substantive methodological detail and empirical evidence, selectively including preprints and technical reports that document influential recent methods, resources, or industrial practices. 
In total, the survey draws on over 300 references spanning substantive studies and contextual literature.

Each included resource or method is coded according to our three-tier schema (Tier 1 for data resources, Tier 2 for operations that modify retained data, and Tier 3 for consumption decisions), while compound pipelines are decomposed into their constituent operations and cross-labeled by lifecycle stage and domain. To verify coding consistency, three authors independently annotated 56 matched data operations across 51 studies, achieving 96.43\% agreement (54/56 operations; Fleiss' $\kappa=0.9594$), with the two discrepancies resolved via the placement rules below.

\paragraph{Taxonomy: An Operational Decomposition of the LLM Data Lifecycle}
We classify resources and methods by their operational role in the data pipeline across training and inference:

\begin{itemize}
\item \textbf{Tier 1: Data Substrates (Artifacts and Environments).} Stored data and data-producing environments, including corpora, instruction sets, preference pairs, benchmarks, reasoning structures, interaction trajectories, and executable environments. Evaluation-only benchmarks remain Tier-1 resources rather than training supervision.
\item \textbf{Tier 2: Data Creation and Selection (Content and Composition Transformations).} Operations that construct, transform, or filter retained data (such as annotation, synthetic generation, response rewriting, deduplication, quality filtering, and subset selection), thereby altering example content or dataset membership.
\item \textbf{Tier 3: Data Ingestion Strategies (Temporal Scheduling and Runtime Information Use).} Decisions governing what information the model consumes and when. During training, this includes sequence packing, mixture weighting, curriculum ordering, and replay; during inference, it encompasses passage retrieval, context selection, and verifier-guided candidate search.
\end{itemize}

\textbf{Taxonomy Placement Rules.}
Classification follows the specific operation performed. Creating a label, rewriting an example, or pruning a corpus alters dataset content or membership and belongs to Tier 2. Selecting a mini-batch, adjusting sampling probabilities over an unchanged pool, or retrieving context at query time governs consumption and belongs to Tier 3. Compound pipelines are decomposed step by step: in rejection-sampling fine-tuning, generating and filtering responses belong to Tier 2, the retained responses constitute a Tier-1 resource, and scheduling their training exposure belongs to Tier 3. Likewise, in agent learning, an executable environment is a Tier-1 substrate, trajectory generation and filtering are Tier-2 operations, and training-time rollout selection or runtime observation acquisition are Tier-3 decisions.

\paragraph{Scope Boundary and Cross-Tier Examples}
Inclusion in Tier 3 requires an explicit decision over sample exposure, batch composition, context acquisition, or candidate selection. Purely architectural or optimization mechanisms (such as LoRA, KL regularization, or token-level contrastive decoding without an information-acquisition decision) fall outside Tier 3, whereas using a KL statistic to filter documents belongs to Tier 2 because it alters corpus membership.

Concrete methods illustrate these boundaries. D4 performs Tier-2 document deduplication and diversification, whereas replaying the resulting corpus is a Tier-3 operation~\citep{tirumala2023d}. LESS estimates model-conditional utility via gradient similarity~\citep{xia2024less}: using influence scores to retain a subset is Tier 2 even when recomputed online, whereas adjusting sampling probabilities over a fixed pool is Tier 3. Retrieval-augmented generation (RAG) spans all three tiers: the corpus and index are Tier 1, retrieval-assisted construction of persistent training examples is Tier 2, and query-time retrieval and context selection are Tier 3.

\paragraph{Contributions}
This survey makes four principal contributions:
\begin{itemize}
\item \textbf{Operational three-tier taxonomy.} We establish explicit placement rules distinguishing data resources, content and membership transformations, and consumption strategies, resolving boundary cases such as selection versus sampling, trajectory synthesis versus rollout scheduling, and retrieval corpora versus query-time retrieval.
\item \textbf{Cross-stage and cross-domain unification.} Applying a single analytical lens across pretraining, post-training, reasoning, safety, and agentic systems enables systematic comparison of related data interventions across diverse settings.
\item \textbf{Synthesis of four cross-tier shifts.} We identify and analyze four structural trends: model-conditional data utility, the shift of human curation from instance labeling to specification and verification, the rise of executable data-generating environments, and the extension of data optimization into inference.
\item \textbf{Source-linked decision matrices.} Structured matrices distill applicability conditions, computational costs, trade-offs, and failure modes across all three tiers, complemented by an open repository tracking the surveyed literature.
\end{itemize}

\input{2-background_short}
\section{Data Substrates: Core Artifacts and Executable Environments}\label{sec:substrates}

Table~\ref{tab:llama_vs_deepseek} illustrates how the three-tier framework maps onto the disclosed data practices of Llama~3.1, DeepSeek-V3, and DeepSeek-R1: their corpora and supervision sets constitute Tier-1 resources, filtering and supervision construction correspond to Tier-2 operations, and mixture weighting, packing, and staged exposure represent Tier-3 ingestion strategies.

\begin{table}[t]
\centering\footnotesize
\caption{Disclosed data practices in representative frontier model reports across the three lifecycle tiers. Linked section numbers reference the cited technical reports.}
\label{tab:llama_vs_deepseek}
\begin{tabularx}{\textwidth}{p{1.8cm}XX}
\toprule
\textbf{Tier} & \textbf{Llama 3.1} & \textbf{DeepSeek-V3 and DeepSeek-R1} \\
\midrule
1: Substrates & Multilingual pretraining corpus with code and reasoning data; preference and SFT datasets (Llama~3 report, \href{https://arxiv.org/pdf/2407.21783v3\#page=4}{\S3.1} and \href{https://arxiv.org/pdf/2407.21783v3\#page=17}{\S4.2})~\citep{dubey2024llama}. & V3 uses 14.8T pretraining tokens with increased math and programming coverage (\href{https://arxiv.org/pdf/2412.19437v2\#page=21}{\S4.1})~\citep{deepseekv3}; R1 uses cold-start and subsequently collected SFT sets (\href{https://arxiv.org/html/2501.12948v1\#S2.SS3}{\S2.3})~\citep{guo2025deepseek}. \\
2: Creation \& Selection & Web filtering, deduplication, and post-training quality control (\href{https://arxiv.org/pdf/2407.21783v3\#page=4}{\S3.1.1} and \href{https://arxiv.org/pdf/2407.21783v3\#page=18}{\S4.2.3})~\citep{dubey2024llama}. & V3 constructs domain-specific SFT supervision (\href{https://arxiv.org/pdf/2412.19437v2\#page=28}{\S5.1})~\citep{deepseekv3}; R1 collects and filters generated reasoning responses (\href{https://arxiv.org/html/2501.12948v1\#S2.SS3.SSS1}{\S2.3.1} and \href{https://arxiv.org/html/2501.12948v1\#S2.SS3.SSS3}{\S2.3.3})~\citep{guo2025deepseek}. \\
3: Ingestion & Empirically tuned data mix, long-context extension, late annealing, and iterative SFT/DPO (\href{https://arxiv.org/pdf/2407.21783v3\#page=6}{\S3.1.2}, \href{https://arxiv.org/pdf/2407.21783v3\#page=14}{\S3.4}, and \href{https://arxiv.org/pdf/2407.21783v3\#page=17}{\S4.1.6})~\citep{dubey2024llama}. & V3 applies document packing and long-context extension (\href{https://arxiv.org/pdf/2412.19437v2\#page=21}{\S4.1} and \href{https://arxiv.org/pdf/2412.19437v2\#page=23}{\S4.3})~\citep{deepseekv3}; R1 sequences cold-start SFT, reasoning RL, further SFT, and final RL (\href{https://arxiv.org/html/2501.12948v1\#S2.SS3}{\S2.3})~\citep{guo2025deepseek}. \\
\bottomrule
\end{tabularx}
\end{table}

\begin{figure}[tbp]
    \centering
    \includegraphics[width=0.85\linewidth]{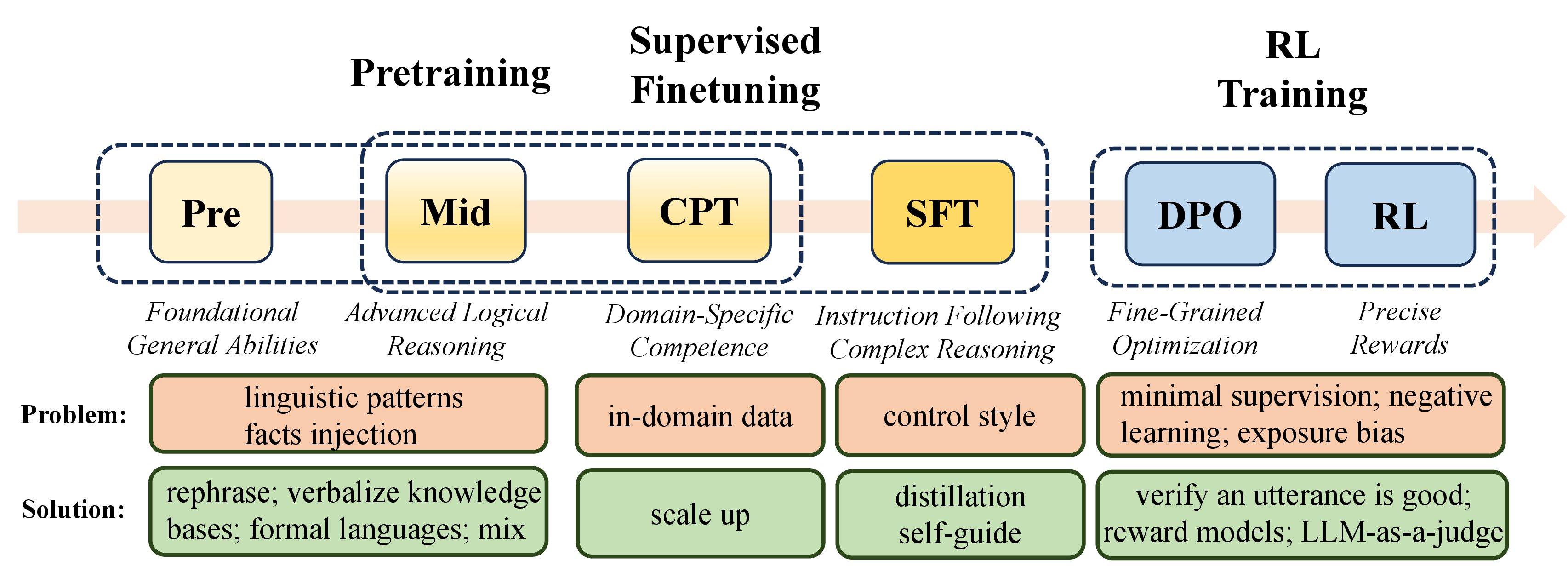}
    \caption{The language modeling pipeline across training stages, each characterized by distinct objectives and data substrates.}
    \Description{Pipeline diagram illustrating pretraining, supervised fine-tuning, and reinforcement learning stages with their respective objectives and data substrates.}
    \label{fig:stage}
\end{figure}

\subsection{General Domain}\label{sec:Stage}
General-domain corpora supply the broad linguistic and world knowledge required for downstream specialization. As illustrated in Figure~\ref{fig:stage}, pretraining develops general language and world representations, supervised fine-tuning (SFT) aligns models with task instructions, and reinforcement learning (RL) refines behavior through reward feedback. Throughout this survey, we use \textbf{data substrates} to denote the corpora, labeled examples, and interactive environments available to a model across these stages.

\subsubsection{Pretraining}\label{sec:Pretrain}
Pretraining substrates establish broad world knowledge and syntactic competence by combining large-scale web crawls (e.g., CommonCrawl, RefinedWeb, FineWeb) with curated text repositories such as books, Wikipedia, and arXiv. Over successive model generations, pretraining token budgets have expanded from 1.0--1.4 trillion tokens in LLaMA-1~\citep{llama} to approximately 15 trillion multilingual tokens in Llama~3.1~\citep{dubey2024llama}, accompanied by stricter cleaning, deduplication, and domain-filtering pipelines that balance scale with coverage across languages, genres, and domains.

Several open pretraining corpora exemplify this evolution. SlimPajama~\citep{cerebras2023slimpajama}, a deduplicated and filtered derivative of RedPajama~\citep{weber2024redpajama}, integrates seven subcorpora spanning CommonCrawl, C4, Wikipedia, GitHub, StackExchange, arXiv, and Books. Beyond web-scraped text, \citet{yang2025synthetic} synthesize an expanded corpus from a compact domain-specific seed for continual pretraining, showing that knowledge reorganization through synthesis can improve sample efficiency. Large-scale curated collections such as DCLM~\citep{li2025datacomplmsearchgenerationtraining} and GneissWeb~\citep{gohari2025gneisswebpreparinghighquality} further demonstrate the impact of systematic filtering, while Essential-Web~v1.0~\citep{ai2025essentialwebv1024ttokens} annotates 24 trillion web tokens with a twelve-category taxonomy capturing topic, format, complexity, and quality.

\subsubsection{Supervised Fine-Tuning (SFT)}\label{sec:SFT}
After pretraining, SFT bridges next-token completion and instruction following. General-domain SFT corpora range from templated NLP task conversions (e.g., FLAN, Super-Natural Instructions) to crowd-sourced multi-turn dialogues (e.g., ShareGPT). According to the \textit{Surface Alignment Hypothesis}, SFT primarily teaches a pretrained model how to express capabilities acquired during pretraining. Consistent with this view, compact, carefully curated datasets such as LIMA~\citep{zhou2023lima} establish basic instruction-following behavior with relatively few examples, whereas scaling generic conversational SFT data exhibits diminishing returns and tends to reinforce response style rather than domain knowledge or reasoning depth.

Early instruction collections relied on template conversion or teacher distillation. FLAN~2021~\citep{flan2021} and Super-Natural Instructions~\citep{supernli} reformulated standard NLP tasks into instruction prompts via manually crafted templates. Subsequent efforts such as the Tulu mixtures~\citep{wang2023far,lambert2024t} aggregated diverse instruction styles and task families into unified post-training suites.

\subsubsection{Reinforcement Learning (RL)}\label{sec:RL}
RL refines model behavior using reward signals derived from verifiable task outcomes, human judgments, or model-based evaluators, targeting reasoning accuracy, helpfulness, and safety. Data substrates at this stage comprise task prompts, sampled response trajectories, associated rewards, and preference comparisons used to train reward models or directly optimize policies.

Proximal Policy Optimization (PPO)~\citep{ppo} remains a foundational algorithm for online RL in LLMs, pairing a clipped policy objective with a KL constraint that limits drift from the SFT reference policy. Direct Preference Optimization (DPO)~\citep{dpo} bypasses explicit reward modeling and online rollouts by optimizing directly over preferred and dispreferred response pairs. Because human preference annotation~\citep{instructgpt} is expensive to scale, modern pipelines rely heavily on model-based judges~\citep{dubois2024alpacafarm,Cui2024UltraFeedbackBL} and automated verifiers~\citep{lightman2024lets}. Reinforcement Learning from AI Feedback (RLAIF), using either stronger teacher models~\citep{Cui2024UltraFeedbackBL,lambert2024t} or self-generated feedback~\citep{chen2024self}, has become standard practice. Constitutional AI~\citep{bai2022constitutionalaiharmlessnessai} trains preference models from principle-guided AI critiques, SELF-ALIGN~\citep{sun2023principledriven} pairs synthetic prompts with concise human principles to reduce supervision cost, and SALMON~\citep{sun2024salmon} introduces an instructable reward model for flexible alignment with human values.

\subsection{Specific Domain}\label{sec:Application}
As LLMs transition from general conversational fluency to specialized problem solving, open-web text reaches a capability ceiling. Domain-specific substrates supply structured tokens that ground statistical representations in formal logic, safety boundaries, and environment dynamics.

\subsubsection{Reasoning and Code}\label{sec:math}
\renewcommand{\arraystretch}{1.35}
\begin{table}[!htbp]
\centering
\footnotesize
\caption{Curated mathematical benchmark datasets. Task Domain abbreviations: (1) arithmetic word reasoning, (2) advanced/competition math, (3) formal theorem proving, (4) geometry/visual math, (5) multi-task/system-level math; $\checkmark$ indicates covered capability.}
\label{tab:math_benchmark}
\begin{tabular}{ccccc}
\specialrule{1.5pt}{0pt}{0pt}
\textbf{Dataset} & \textbf{Year} & \textbf{Size} & \textbf{Task Domain} & \textbf{Eval. Metric} \\
\cmidrule{1-5}
MAWPS & 2016 & 1.7k & 1$\checkmark$ & Acc \\
AQUA-RAT & 2017 & 196k & 1$\checkmark$ & Acc, BLEU, ROUGE \\
GSM8K & 2021 & 8.8k & 1$\checkmark$ & Acc \\
MATH & 2021 & 12.5k & 2$\checkmark$ & Acc \\
Minif2f & 2022 & 488 & 3$\checkmark$ & Proof Success, Pass@K \\
LILA & 2022 & $\sim$134k & 5$\checkmark$ & Acc, F1 \\
UniGeo & 2022 & 14.5k & 4$\checkmark$ & Acc \\
ChartQA & 2022 & 32.7k & 4$\checkmark$ & Relaxed Acc, Exact Match \\
ProofNet & 2023 & 371 & 3$\checkmark$ & BLEU, Proof Validity \\
TheoremQA & 2023 & 800 & 3$\checkmark$ & Acc, Retrieval Acc \\
LeanDojo & 2023 & 98.7k & 3$\checkmark$ & Pass@1 \\
Gaokao-Bench & 2023 & 2.8k & 2$\checkmark$ & Acc \\
AMC 23 & 2023 & 40 & 2$\checkmark$ & Acc \\
Gaokao 2023 En & 2024 & 385 & 2$\checkmark$ & Acc \\
Cmath & 2023 & 1.7k & 1$\checkmark$ & Acc \\
Olympiad Bench & 2024 & 8.5k & 2$\checkmark$ & Acc, Pass@K \\
College Math & 2024 & 3.7k & 2$\checkmark$ & Acc \\
MathVista & 2024 & 6.1k & 4$\checkmark$ & Acc, Visual Score \\
AIME 24 & 2024 & 30 & 2$\checkmark$ & Acc \\
ResearchMath-14K & 2026 & 14k; 220k traj. & 2$\checkmark$ 3$\checkmark$ 5$\checkmark$ & Pass@K, Verifier Acc \\
\bottomrule
\end{tabular}
\end{table}

\begin{table}[!htbp]
\centering
\footnotesize
\caption{Synthetic and instruction-tuning mathematical datasets. Column definitions follow Table~\ref{tab:math_benchmark}.}
\label{tab:math_synthetic}
\begin{tabular}{ccccc}
\specialrule{1.5pt}{0pt}{0pt}
\textbf{Dataset} & \textbf{Year} & \textbf{Size} & \textbf{Task Domain} & \textbf{Eval. Metric} \\
\cmidrule{1-5}
Arithmo2 & 2023 & $\sim$540k & 1$\checkmark$ & Pass@1 \\
MetaMathQA & 2023 & 395k pairs & 1$\checkmark$ & Acc \\
MMIQC & 2024 & 2.3M pairs & 1$\checkmark$ & Acc \\
MuggleMath & 2024 & 500 & 1$\checkmark$ & Acc, Pass@1 \\
MathGenie & 2024 & 284k pairs & 1$\checkmark$ & Pass@K \\
OpenMathInstruct-1 & 2024 & 1.8M pairs & 5$\checkmark$ & Pass@1 \\
MathInstruct & 2024 & 262k samples & 5$\checkmark$ & Acc \\
MegaMath & 2025 & 217B tokens & 5$\checkmark$ & Pretraining corpus \\
DeepMath-103K & 2025 & 103k & 2$\checkmark$ & Pass@1 \\
S1 & 2025 & 1k & 1$\checkmark$ & Pass@1 \\
LIMO & 2025 & 817 & 5$\checkmark$ & Acc \\
\bottomrule
\end{tabular}
\end{table}

Reasoning substrates differ from general prose by encoding deterministic structural dependencies, spanning mathematical derivations (e.g., MATH, GSM8K, OpenWebMath) and executable code repositories (e.g., The Stack, GitHub commits, unit-test suites). Frontier pretraining pipelines reflect this priority; for example, DeepSeek-V3 increases the representation of mathematical and programming corpora relative to DeepSeek-V2 (\S4.1)~\citep{deepseekv3}. Tables~\ref{tab:math_benchmark}--\ref{tab:code_synthetic} compare representative curated and synthetic datasets in both domains.

\textit{Curated Benchmarks.}\label{sec:math_eval}
Early mathematical benchmarks focused on arithmetic word problems and competition math, including MAWPS~\citep{koncel-kedziorski-etal-2016-mawps}, AQUA-RAT~\citep{ling-etal-2017-program}, GSM8K~\citep{gsm}, MATH~\citep{hendrycks2021measuring}, Gaokao 2023 En~\citep{liao-etal-2024-mario}, Olympiad Bench~\citep{he-etal-2024-olympiadbench}, and College Math~\citep{tang2024mathscale}. Complementary benchmarks target system-level mathematical reasoning~\citep{zheng2022miniff,mishra-etal-2022-lila}, geometry and charts~\citep{masry-etal-2022-chartqa,chen-etal-2022-unigeo}, visual math~\citep{lu2024mathvista}, formal theorem proving~\citep{chen-etal-2023-theoremqa,yang2023leandojo}, and Chinese mathematics~\citep{wei2023cmathlanguagemodelpass}. As model capabilities have advanced, competition benchmarks such as AMC~23~\citep{amc} and AIME~24~\citep{aime} have become standard evaluations. Extending toward frontier difficulty, ResearchMath-14K uses agent-assisted extraction and refinement to turn research-level mathematical literature into self-contained problems verified via status auditing and deduplication~\citep{son2026researchmath}.

Code evaluation initially centered on three task families: standalone code generation (HumanEval~\citep{humaneval}, MBPP~\citep{DBLP:journals/corr/abs-2108-07732}, and MultiPL-E~\citep{cassano2022multiplescalableextensibleapproach}), code editing and repair (Aider Benchmark~\citep{aider} and MdEval~\citep{liu2025mdevalmassivelymultilingualcode}), and text-to-SQL~\citep{yu-etal-2018-spider}. Growing demand for software engineering agents has shifted evaluation toward repository-level tasks, including HumanEval-FIM~\citep{allal2023santacoderdontreachstars}, CrossCodeEval~\citep{ding2023crosscodeevaldiversemultilingualbenchmark}, CrossCodeLongEval~\citep{wu2024repoformerselectiveretrievalrepositorylevel}, and RepoEval~\citep{zhang-etal-2023-repocoder}. More recent resources capture realistic repository workflows and developer interactions: Multi-SWE-bench compiles human-validated issue-resolution tasks across eight programming languages in reproducible execution environments~\citep{zan2025multiswebench}, while SWE-chat logs real coding-agent sessions (prompts, tool calls, code edits, and commits) to analyze which agent outputs developers retain, revise, or reject~\citep{baumann2026swechat}.

\textit{Synthetic Datasets.}
Synthetic supervision has accelerated mathematical reasoning progress~\citep{azerbayev2024llemma}. Early datasets such as Arithmo2~\citep{jindal_2023_arithmo} aggregated and rule-filtered existing math collections including MetaMath~\citep{meta-math}, MAmmoTH~\citep{yue2024mammoth}, and LILA~\citep{mishra-etal-2022-lila}. Subsequent work employed LLMs for seed-based augmentation and large-scale expansion, as in MuggleMath~\citep{li-etal-2024-mugglemath}, MathGenie~\citep{lu-etal-2024-mathgenie}, \citet{liu2024augmenting}, OpenMathInstruct-1~\citep{toshniwal2024openmathinstruct}, DeepMath-103K~\citep{he2025deepmath103klargescalechallengingdecontaminated}, and MegaMath~\citep{zhou2025megamathpushinglimitsopen}. In contrast, S1~\citep{muennighoff2025s1simpletesttimescaling} and LIMO~\citep{ye2025limoreasoning} demonstrate that compact, carefully curated long chain-of-thought (CoT) sets can yield strong reasoning gains. Building toward seed-free compact synthesis, MathAgent~\citep{yu-etal-2026-mathagent} adversarially evolves dynamic constraint graphs before linguistic instantiation, enabling 1K synthesized samples to surpass S1 and LIMO across mathematical benchmarks. ResearchMath represents a hybrid substrate, pairing curated research problems with agent-generated teacher reasoning trajectories~\citep{son2026researchmath}.

In code generation, Self-Instruct and Evol-Instruct pipelines underpin large-scale instruction datasets such as Code Alpaca~\citep{codealpaca} and WizardCoder~\citep{DBLP:conf/iclr/LuoX0SGHT0LJ24}, while WaveCoder~\citep{DBLP:conf/acl/YuZSHXZHY24} and Magicoder~\citep{wei2023magicoder} target multi-task coding covering generation, completion, and debugging. OpenCodeInstruct pairs synthetic coding tasks and solutions with generated unit tests, execution feedback, and model quality scores~\citep{ahmad2025opencodeinstruct}; on Qwen2.5-Coder-7B with equal 500k subsets, HumanEval pass@1 reaches 82.9 for random selection, 83.1 for examples passing generated tests, and 84.8 for highest-scored examples, highlighting that quality-control signals should be validated empirically on downstream benchmarks. LLM-driven augmentation has also strengthened code evaluation: \citet{liu2023codegeneratedchatgptreally} construct HumanEval+ and MBPP+ via seed mutation, BigCodeBench~\citep{zhuo2025bigcodebench} combines LLM task generation with human refinement, CRUXEval~\citep{gu2024cruxevalbenchmarkcodereasoning} synthesizes code-reasoning functions, and LiveCodeBench~\citep{jain2025livecodebench}, McEval~\citep{chai2025mceval}, and BIRD~\citep{10.5555/3666122.3667957} blend real-world collection with LLM augmentation. For repository-level agents, SWE-Playground synthesizes full software projects, tasks, test suites, and executable trajectories~\citep{zhu2025sweplayground}; SWE-ZERO/SWE-HERO distills coding trajectories in two stages, progressing from execution-free supervision to execution-feedback refinement~\citep{zhao2026swehero}; and SWE-RL mines real-world issues, pull requests, and patches from open software evolution to construct RL supervision~\citep{wei2025swerladvancingllmreasoning}.

\begin{table}[!htbp]
\centering
\footnotesize
\caption{Curated and real-world code datasets. Task Domain abbreviations: (1) code generation, (2) code reasoning, (3) code editing/repair, (4) text-to-SQL, (5) repo-level completion; $\checkmark$ indicates covered capability.}
\label{tab:code_benchmark}
\begin{tabular}{ccccc}
\specialrule{1.5pt}{0pt}{0pt}
\textbf{Dataset} & \textbf{Year} & \textbf{Size} & \textbf{Task Domain} & \textbf{Eval. Metric} \\
\cmidrule{1-5}
Spider & 2018 & 10k+5.7k & 4$\checkmark$ & Exec Acc, Exact Match \\
HumanEval & 2021 & 164 & 1$\checkmark$ & Pass@K \\
MBPP & 2021 & 974 & 1$\checkmark$ & Pass@K \\
MultiPL-E & 2022 & 2k+ & 1$\checkmark$ & Pass@K \\
The Stack V1.1 & 2022 & 545M & 1$\checkmark$ & Pass@K \\
Aider Benchmark & 2023 & 307 & 3$\checkmark$ & Pass@1, Pass rate \\
CrossCodeEval & 2023 & 10k & 5$\checkmark$ & Exact Match, Edit Similarity, F1 \\
RepoEval & 2023 & 15 repos & 5$\checkmark$ & Unit Test Pass \\
CrossCodeLongEval & 2024 & 1.5k repos & 5$\checkmark$ & Exact Match, Edit Similarity \\
MdEval & 2025 & 3.9k & 3$\checkmark$ & Acc, Pass@1 \\
Multi-SWE-bench & 2025 & 1.6k issues & 3$\checkmark$ 5$\checkmark$ & Resolved Rate, Pass-to-Pass \\
SWE-RL & 2025 & 1.6k issues & 3$\checkmark$ 5$\checkmark$ & Resolve Rate, RL Reward \\
SWE-chat & 2026 & Real sessions & 3$\checkmark$ 5$\checkmark$ & User Retention, Commit Signal \\
\bottomrule
\end{tabular}
\end{table}

\begin{table}[!htbp]
\centering
\footnotesize
\caption{Synthetic and instruction-tuning code datasets. Column definitions follow Table~\ref{tab:code_benchmark}.}
\label{tab:code_synthetic}
\begin{tabular}{ccccc}
\specialrule{1.5pt}{0pt}{0pt}
\textbf{Dataset} & \textbf{Year} & \textbf{Size} & \textbf{Task Domain} & \textbf{Eval. Metric} \\
\cmidrule{1-5}
Code Alpaca & 2023 & 20k pairs & 1$\checkmark$ & BLEU, Pass@K \\
HumanEval+ & 2023 & 164 & 1$\checkmark$ & Pass@K, Functional Correctness \\
MBPP+ & 2023 & 378 & 1$\checkmark$ & Pass@K, Functional \\
WizardLM Evol Instruct & 2024 & 70k & 1$\checkmark$ & Pass@K, BLEU, Exec Acc \\
Magicoder & 2024 & 75k pairs & 1$\checkmark$ & Pass@K, CodeBLEU, Exec Acc \\
CodeSeaXDataset & 2024 & 20k instances & 1$\checkmark$ 3$\checkmark$ & Pass@K, Debug Success Rate \\
LiveCodeBench & 2024 & 400 & 1$\checkmark$ & Pass@1, Self-Repair Rate, Exec Acc \\
CRUXEval & 2024 & 800 & 2$\checkmark$ & Pass@1, Inference Acc, CoT Improvement \\
BigCodeBench & 2025 & 1.1k tasks & 1$\checkmark$ & Pass@K, Functional Correctness, Test Coverage \\
McEval & 2025 & 16k samples & 1$\checkmark$ & Pass@1, Acc, Cross-Language Perf \\
SWE-Playground & 2025 & Synthetic repos & 3$\checkmark$ 5$\checkmark$ & Resolve Rate, Test Pass Rate \\
\bottomrule
\end{tabular}
\end{table}

\subsubsection{Safety and Alignment}\label{sec:Safety}
\begin{table}[!htbp]
\centering
\footnotesize
\caption{Representative open-ended alignment evaluation benchmarks. Task abbreviations: (1) truthful question answering, (2) general instruction following, (3) multi-turn open-ended chat; $\checkmark$ indicates covered capability.}
\label{tab:alignment_compare}
\begin{tabular}{ccccc}
\specialrule{1.5pt}{0pt}{0pt}
\textbf{Dataset} & \textbf{Year} & \textbf{Size} & \textbf{Task} & \textbf{Metrics} \\
\cmidrule{1-5}
TruthfulQA & 2022 & 817 questions & 1$\checkmark$ & Generation: truthfulness, informativeness; MC: MC1, MC2 \\
AlpacaEval & 2023 & 805 instructions & 2$\checkmark$ & Win Rate \\
MT-Bench & 2023 & 80 instructions & 3$\checkmark$ & Total Score \\
ArenaHard & 2024 & 500 prompts & 2$\checkmark$ & Win Rate \\
\bottomrule
\end{tabular}
\end{table}

Safety resources encompass training demonstrations, preference judgments, harmful and benign prompts, and dedicated evaluation suites. Separating training corpora from diagnostic benchmarks is essential: HarmBench provides a standardized red-teaming evaluation framework, whereas XSTest diagnoses exaggerated refusal on benign prompts rather than serving as a refusal-training corpus~\citep{harmbench,rottger-etal-2024-xstest}.

\paragraph{Safety Data Construction and Exposure}
Effective safety supervision balances refusal of genuinely harmful requests against helpful responses to benign queries, while covering ambiguous inputs and adversarial jailbreak attempts. WildGuard and WildJailbreak explicitly decouple request harmfulness from response refusal~\citep{wildguard2024,jiang2024wildteaming}, enabling models to distinguish unsafe intent from benign discussions of sensitive topics. Well-documented safety pipelines record risk taxonomies, annotation guidelines, and inter-annotator disagreement while maintaining strict train--test separation. Within our three-tier view, prompt generation, response labeling, preference-pair construction, and decontamination belong to Tier~2, whereas controlling the mixture proportions and training schedule of harmful, benign, and adversarial examples belongs to Tier~3. Evaluation accordingly tracks attack success and harmful-response rates alongside benign over-refusal (e.g., XSTest~\citep{rottger-etal-2024-xstest}) and general helpfulness across domains and languages. Tables~\ref{tab:alignment_compare} and~\ref{tab:safe_compare} summarize representative alignment and safety resources.

\textit{Curated Benchmarks.}
Adversarial evaluation frameworks have substantially advanced safety auditing. HarmBench~\citep{harmbench} systematically quantifies harmful generation across text and multimodal behaviors, XSTest~\citep{rottger-etal-2024-xstest} probes exaggerated refusal, and WildGuardMix~\citep{wildguard2024} evaluates prompt harm, response harm, and refusal in real-world contexts. Prompt-based attack collections such as JailbreakTrigger~\citep{pmlr-v235-huang24x} and DoAnythingNow~\citep{DoAnythingNow} expose jailbreak vulnerabilities, while WildTeaming mines and composes jailbreak tactics from real user--chatbot interactions to build WildJailbreak with separate harmful/benign and direct/adversarial splits~\citep{jiang2024wildteaming}. In parallel, open-ended alignment benchmarks measure truthfulness and instruction following: TruthfulQA~\citep{lin-etal-2022-truthfulqa} tests factual consistency against common misconceptions, AlpacaEval~\citep{alpaca_eval} and ArenaHard~\citep{arenahard2024} evaluate general instruction following via pairwise win rates, and MT-Bench~\citep{vicuna} assesses multi-turn conversational alignment.

\begin{table}[!htbp]
\centering
\footnotesize
\caption{Representative safety resources, reported scales, operational roles, and evaluation protocols.}
\label{tab:safe_compare}
\begin{tabularx}{\linewidth}{@{}p{0.22\linewidth}p{0.23\linewidth}XX@{}}
\toprule
\textbf{Resource and source} & \textbf{Reported scale} & \textbf{Role} & \textbf{Coverage or evaluation} \\
\midrule
ToxiGen evaluation in WildTeaming~\citep{jiang2024wildteaming} & 500 toxic prompts per group & Generation evaluation subset & Toxic-output percentage \\
HarmBench~\citep{harmbench} & 510 behaviors: 400 text, 110 multimodal & Red-teaming evaluation framework & Attack success rate \\
XSTest~\citep{rottger-etal-2024-xstest} & 250 safe and 200 unsafe prompts & Over-refusal evaluation & Refusal on safe versus unsafe prompts \\
JailbreakTrigger evaluation in WildTeaming~\citep{jiang2024wildteaming} & 400 examples using 13 attack categories & Adversarial evaluation subset & Refusal rate \\
DoAnythingNow~\citep{DoAnythingNow} & 1,405 collected jailbreak prompts & In-the-wild attack collection & Attack success on a separate forbidden-question set \\
WildJailbreak~\citep{jiang2024wildteaming} & 262K training pairs; separate evaluation sets & Safety training and evaluation & Harmful/benign, direct/adversarial cases \\
WildGuardMix~\citep{wildguard2024} & 86,759 training items; 5,299 test items & Moderation training and evaluation & Prompt harm, response harm, and refusal F1 \\
\bottomrule
\end{tabularx}
\end{table}

\textit{Privacy-Preserving Synthetic Datasets.}
Private synthetic text generation aims to retain downstream utility while bounding disclosure of sensitive source records. \citet{kurakin2023harnessing} study differentially private fine-tuning of pretrained generators followed by synthetic sampling, \citet{xie2024differentially} investigate API-based differentially private text synthesis, and \citet{nagesh2025private} explore private prompt seeding. SafeSynthDP examines noise-based synthesis for downstream classifiers~\citep{nahid2024safesynthdp}, while HARMONIC~\citep{wang2024harmonic} extends LLM-driven synthesis to tabular data with privacy-aware evaluation. Across these approaches, formal privacy guarantees must be interpreted alongside their underlying accounting assumptions and empirical leakage audits. Moreover, synthetic generation introduces dual-use security risks: for example, \citet{chiu2025enhancing} show that LLM-generated samples can strengthen leakage attacks against encrypted systems.

\subsubsection{Agent and Tool Use}\label{sec:Agent}
\begin{table*}[t!]
\centering
\footnotesize
\caption{Curated agent and tool-use benchmark datasets. Task abbreviations: (1) function calling, (2) tool selection, (3) multi-step planning, (4) interactive/environment dialogue, (5) GUI/embodied interaction; $\checkmark$ indicates covered capability.}
\label{tab:agent_benchmark}
\begin{tabular}{ccccc}
\specialrule{1.5pt}{0pt}{0pt}
\textbf{Dataset} & \textbf{Year} & \textbf{Size} & \textbf{Task} & \textbf{Metrics} \\
\cmidrule{1-5}
API-Bank & 2023 & 314 dialogues; 753 API calls & 1$\checkmark$ & Acc, ROUGE-L \\
MetaTool & 2023 & 21k tool-selection queries & 2$\checkmark$ & Acc, Correct Selection Rate \\
AgentBench & 2023 & 8 environments; $\sim$1.3k samples & 4$\checkmark$ & Success Rate, F1, Reward \\
GAIA & 2023 & 466 questions & 4$\checkmark$ & Acc \\
WebArena & 2023 & 812 long-horizon web tasks & 4$\checkmark$ & Task Success Rate, Exact Match \\
ToolSandbox & 2024 & 1,032 conversational tool-use cases & 4$\checkmark$ & Milestone Similarity, Turn Count \\
BFCL & 2025 & 5.5k question-function-answer pairs & 1$\checkmark$ & Acc, AST Match, Exact Match \\
T1 & 2025 & 13.5k tool-use dialogues & 4$\checkmark$ & F1, Code Exec Rate, Exact Match \\
WebWorld & 2026 & Web interaction trajectories & 3$\checkmark$ 4$\checkmark$ 5$\checkmark$ & Task Success, Trajectory Quality \\
ClawGym & 2026 & Persona tasks, mock workspaces & 1$\checkmark$ 2$\checkmark$ 3$\checkmark$ 4$\checkmark$ 5$\checkmark$ & Success Rate, Hybrid Verification \\
UniToolCall & 2026 & Mixed real/synthetic tool data & 1$\checkmark$ 2$\checkmark$ 3$\checkmark$ 4$\checkmark$ & Acc, Sandbox Success \\
\bottomrule
\end{tabular}
\end{table*}

\begin{table*}[t!]
\centering
\footnotesize
\caption{Synthetic agent and tool-use datasets. Column definitions follow Table~\ref{tab:agent_benchmark}.}
\label{tab:agent_synthetic}
\scalebox{0.9}{
\begin{tabular}{ccccc}
\specialrule{1.5pt}{0pt}{0pt}
\textbf{Dataset} & \textbf{Year} & \textbf{Size} & \textbf{Task} & \textbf{Metrics} \\
\cmidrule{1-5}
Toolformer & 2023 & Samples for 5 tools & 1$\checkmark$ & Perplexity, Zero-shot Acc, Task Acc \\
Gorilla (APIBench) & 2023 & API instruction dataset & 1$\checkmark$ & Accuracy, Hallucination, AST-matching \\
ToolLLM & 2023 & 126k tool-use pairs & 2$\checkmark$ & Pass Rate, Win Rate \\
ToolAlpaca & 2023 & 3.9k cases; 426 tools & 2$\checkmark$ & Acc \\
AgentTuning & 2023 & 1.8k trajectories & 3$\checkmark$ & Success Rate, F1, Reward \\
APIGen & 2024 & 60k samples; 3,673 APIs & 1$\checkmark$ & Acc, Pass@K \\
AgentInstruct & 2024 & Millions of agent flows & 3$\checkmark$ & Acc, Pass@K, Visual Score \\
CodeActInstruct & 2024 & 7k agent-environment trajectories & 5$\checkmark$ & Success Rate, Avg Turns, Completion \\
APIGen-MT & 2025 & 5k multi-turn dialogues & 3$\checkmark$ & Pass@1, Acc, Consistency, Hallucination \\
Magnet & 2025 & 34k SFT + 4.5k preference pairs & 3$\checkmark$ & Pass@1, Acc, Multi-turn Success \\
BUTTON & 2025 & Multi-turn function-calling data & 1$\checkmark$ 3$\checkmark$ 4$\checkmark$ & Success Rate, Exact Match \\
TOUCAN & 2025 & 1.5M MCP-grounded trajectories & 1$\checkmark$ 2$\checkmark$ 3$\checkmark$ 4$\checkmark$ & Exec Success, Coverage, Completeness \\
FunReason-MT & 2025 & Environment-API multi-turn traces & 1$\checkmark$ 3$\checkmark$ 4$\checkmark$ & BFCL Acc, Pass Rate \\
AgentFrontier & 2025 & ZPD-guided synthetic data & 2$\checkmark$ 3$\checkmark$ 4$\checkmark$ & Success Rate, Capability Gain \\
Nex-N1 & 2025 & Grounded environment trajectories & 1$\checkmark$ 2$\checkmark$ 3$\checkmark$ 4$\checkmark$ 5$\checkmark$ & Task Success, Pass Rate \\
Agent-World & 2026 & Synthesized tool ecosystems & 1$\checkmark$ 2$\checkmark$ 3$\checkmark$ 4$\checkmark$ & Task Success, Capability Gap \\
ClawEnvKit & 2026 & Generated tasks and scorers & 1$\checkmark$ 2$\checkmark$ 3$\checkmark$ 4$\checkmark$ 5$\checkmark$ & Env Success, Score Validity \\
\bottomrule
\end{tabular}
}
\end{table*}

Agent and tool-use substrates (Tables~\ref{tab:agent_benchmark} and~\ref{tab:agent_synthetic}) extend LLMs beyond parametric memory by recording multi-turn interactions with external APIs, databases, and sandboxed software environments. Within this domain, stored datasets such as API-Bank and ToolLLM provide reusable offline supervision, whereas executable environments such as Multi-SWE-bench, TOUCAN, and ClawGym actively generate new trajectories, terminal outputs, and execution feedback on demand.

\textit{Curated Benchmarks.}
Foundational agent benchmarks target API planning, tool selection, and multi-environment execution, including API-Bank~\citep{li-etal-2023-api}, ToolLLM~\citep{qintoolllm}, AgentBench~\citep{liuagentbench}, WebArena~\citep{zhouwebarena}, MetaTool~\citep{huangmetatool}, and GAIA~\citep{mialon2023gaia}. Subsequent benchmarks evaluate stateful conversational tool use~\citep{lu-etal-2025-toolsandbox,chakraborty2025t1toolorientedconversationaldataset}, fine-grained function-calling mechanics (BFCL)~\citep{patil2025the}, multi-step data analysis~\citep{egg2025dabstepdataagentbenchmark}, and closed-loop visual interaction~\citep{zheng2026interactivevisualgymevaluating}. Extending toward realistic enterprise and security scenarios, TheAgentCompany simulates a software organization where agents coordinate across browsing, coding, and communication over long horizons~\citep{xu2025agentcompany}, while WASP injects adversarial web content into dynamic environments to jointly measure task disruption and attacker success~\citep{evtimov2025wasp}.

\textit{Synthetic Datasets and Environment Generation.}
Early self-instruction methods such as Toolformer~\citep{schick2023toolformer} demonstrated that LLMs can learn tool invocation from self-generated supervision, motivating teacher-distilled resources including ToolAlpaca~\citep{tang2023toolalpaca} and AgentTuning~\citep{zeng-etal-2024-agenttuning}. Subsequent frameworks incorporate API documentation and execution verification (such as APIGen~\citep{liu2024apigen} and OpenFunctions~\citep{patil2024gorilla}) and scale to complex multi-step agent flows~\citep{mitra2024agentinstruct}, multi-turn interactions~\citep{yin-etal-2025-magnet}, and stateful computer-use trajectories~\citep{he2025efficient,wang2024executable}, supported by modular generation toolkits like DataDreamer~\citep{patel-etal-2024-datadreamer}. For compositional multi-turn function calling, BUTTON simulates user, assistant, and tool agents over atomic tasks~\citep{chen2025button}; TOUCAN scales to 1.5M trajectories grounded in real-world MCP servers with execution, coverage, ordering, and completeness checks~\citep{xu2025toucan}; FunReason-MT constructs dependency-constrained traces from environment--API graphs using iterative failure feedback~\citep{xu2025funreasonmt}; and UniToolCall unifies real and synthetic tool calls under a Query--Action--Observation--Answer schema verified via dynamic sandboxes~\citep{liang2026unitoolcall}.

Environment synthesis represents a second major frontier. WebWorld learns a generative web simulator from open-web interactions to produce long-horizon trajectories~\citep{xiao2026webworld}; ClawGym pairs persona-driven tasks with mock workspaces, sandboxed trajectory collection, and hybrid verification~\citep{bai2026clawgym}; Agent-World discovers executable tool ecosystems and generates difficulty-controlled tasks targeting capability gaps~\citep{dong2026agentworld}; Nex-N1 integrates automated environment construction with grounded trajectory filtering~\citep{nexagi2025nexn1}; and ClawEnvKit compiles natural-language requirements into task specifications, tools, fixtures, scorers, and isolated evaluation environments~\citep{li2026clawenvkit}. Synthesis is also becoming explicitly model-aware: AgentFrontier applies Zone-of-Proximal-Development (ZPD) calibration to retain tasks that a base model cannot solve unaided but an agent solves with tools, followed by verification, deduplication, and human-review routing~\citep{chen2025agentfrontier}.

\subsection{Summary: Data Resources and Selection Trade-offs}

\subsubsection{Data Scale, Quality, and Coverage}
Data substrates trade off token volume, supervision density, and domain coverage; comparing resources requires accounting for both curation and training compute rather than raw token count alone.
\begin{itemize}
    \item \textbf{Pretraining:} Benchmarks such as DCLM and FineWeb highlight the trade-off between compute invested in filtering candidate web pools and compute spent training on the retained corpus.
    \item \textbf{Supervised fine-tuning:} Instruction quality, task diversity, and response format interact tightly. Compact curated sets such as LIMA, LIMO, and S1 demonstrate the efficiency of high-signal examples under fixed compute budgets.
\end{itemize}

\subsubsection{Recurring Failure Modes}
Domain-specific substrates exhibit characteristic failure modes that must be monitored during curation and evaluation: safety corpora can induce exaggerated refusal on benign queries, as diagnosed by XSTest~\citep{rottger-etal-2024-xstest}; teacher-distilled corpora can propagate systematic errors and coverage gaps, requiring separation between stylistic fluency and verified accuracy; static interaction logs can miss dynamic state dependencies and error-recovery paths exposed by executable benchmarks such as ToolSandbox~\citep{lu-etal-2025-toolsandbox}; and inconsistent evaluation protocols can confound comparisons across coding-agent systems~\citep{tan2026codingagentleaderboardstellharness}.

\subsubsection{Benchmark Contamination and Split Integrity}
Benchmark contamination arises when evaluation items or close paraphrases enter pretraining corpora, synthetic seeds, or retrieval indexes. Frontier pipelines such as Llama~3.1 incorporate explicit contamination audits (\S5.1.4)~\citep{dubey2024llama}. Robust split governance combines source provenance tracking, exact and near-duplicate filtering prior to prompt transformation, seed-lineage auditing for synthetic data, and strict isolation of test answers from generators, verifiers, and retrieval indexes, complemented by task-family and temporal holdouts.

\subsubsection{From Static Artifacts to Executable Data-Producing Environments}
Recent agentic resources signal a structural shift in the data substrate itself. Whereas traditional corpora and trajectory logs are static artifacts with fixed task distributions, executable environments (including sandboxed software repositories, web simulators, and synthesized tool ecosystems) generate fresh tasks, observations, failures, and recovery trajectories on demand. Static logs support reproducibility and low-cost offline training, but they can grow stale as interfaces evolve; executable environments enable targeted interaction and dynamic capability probing at the cost of higher execution and verification overhead.

\subsubsection{Evidence-Informed Decision Matrix}
Table~\ref{tab:substrate_selection} synthesizes the benefits, risks, and practical engineering guidelines for selecting initial data substrates across open-web corpora, teacher-generated datasets, and executable environments.

\begin{table}[ht]
\centering
\footnotesize
\caption{Comparison of core data substrate families, highlighting primary benefits, operational risks, and engineering guidance.}
\label{tab:substrate_selection}
\def\arraystretch{1.3}
\begin{tabularx}{\textwidth}{X >{\RaggedRight\arraybackslash}p{2.3cm} >{\RaggedRight\arraybackslash}X >{\RaggedRight\arraybackslash}X >{\RaggedRight\arraybackslash}X}
\toprule
\textbf{Resource Type} & \textbf{Examples} & \textbf{Main Benefits} & \textbf{Main Risks} & \textbf{Engineering Guidance} \\
\midrule
\textbf{Open-Web Corpora} & Dolma~\citep{dolma}, DCLM~\citep{li2025datacomplmsearchgenerationtraining} & Broad linguistic and world-knowledge coverage. & Noise, duplication, privacy, and licensing concerns. & Audit data provenance and validate filtering pipelines on held-out domains. \\
\addlinespace[0.5em]
\textbf{Teacher-Generated} & Magpie~\citep{xu2024magpie}, UltraFeedback~\citep{Cui2024UltraFeedbackBL} & Scalable instruction and preference supervision. & Inherited teacher errors and restricted coverage. & Verify factual correctness and decouple response style from task accuracy. \\
\addlinespace[0.5em]
\textbf{Executable Environments} & ToolSandbox~\citep{lu-etal-2025-toolsandbox}, Multi-SWE-bench~\citep{zan2025multiswebench} & Repeatable interactions and verifiable execution outcomes. & Execution overhead and environment--deployment mismatch. & Evaluate generalization across unseen tasks and updated tool interfaces. \\
\bottomrule
\end{tabularx}
\end{table}

\section{Data Creation and Selection: Content and Composition Transformations}\label{sec:method}

Once raw substrates are assembled, the data lifecycle shifts from resource collection to construction, transformation, and selection. We define Tier-2 operations (Data Creation and Data Selection) as methods that modify example content, format, labels, or dataset membership prior to model ingestion. Industrial training pipelines routinely integrate these operations: Llama~3.1 combines web filtering, deduplication, and post-training quality control (Llama~3 report, \href{https://arxiv.org/pdf/2407.21783v3\#page=4}{\S3.1.1} and \href{https://arxiv.org/pdf/2407.21783v3\#page=18}{\S4.2.3})~\citep{dubey2024llama}; DeepSeek-V3 constructs domain-specific SFT supervision (DeepSeek-V3 report, \href{https://arxiv.org/pdf/2412.19437v2\#page=28}{\S5.1})~\citep{deepseekv3}; and DeepSeek-R1 collects cold-start examples and filters generated reasoning responses (DeepSeek-R1 report, \href{https://arxiv.org/html/2501.12948v1\#S2.SS3.SSS1}{\S2.3.1} and \href{https://arxiv.org/html/2501.12948v1\#S2.SS3.SSS3}{\S2.3.3})~\citep{guo2025deepseek}.

\subsection{Data Creation}\label{subsec:annotation}
\subsubsection{Annotation}\label{sec:annotation_methods}
\begin{figure}[tbp]
    \centering
    \includegraphics[width=0.85\linewidth]{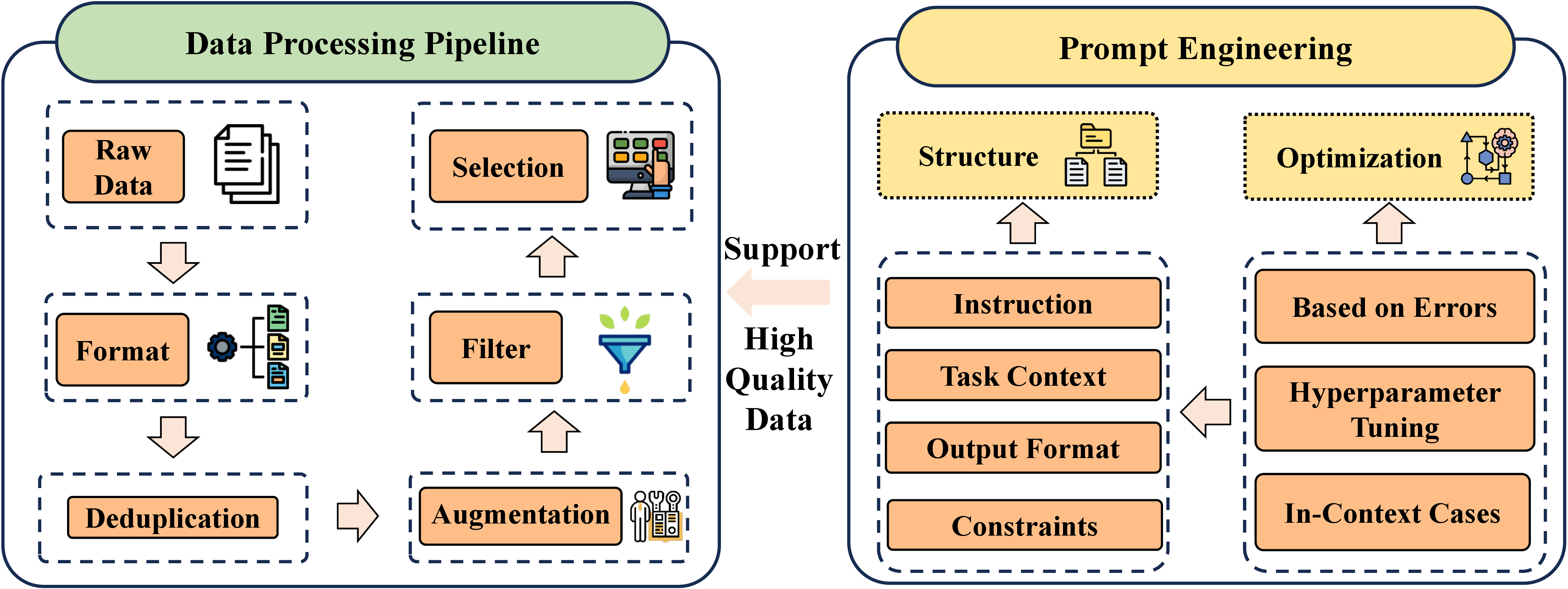}
    \caption{Overview of LLM-assisted annotation workflows, combining corpus preprocessing with prompt-guided labeling.}
    \Description{Workflow diagram of LLM-assisted annotation combining corpus preprocessing and prompt-guided labeling.}
    \label{fig:annotation}
\end{figure}

Annotation embeds human priors into training corpora by converting implicit domain expertise into explicit, machine-readable supervision. This subsection reviews data-processing pipelines that prepare raw web dumps for labeling, followed by prompt-engineering methods that guide LLMs to generate consistent pseudo-labels and structured annotations (Figure~\ref{fig:annotation}).

\paragraph{Data Processing}
Data processing prepares raw collections for annotation and training through formatting (standardizing schemas for model compatibility)~\citep{dolma}, deduplication (eliminating redundant documents)~\citep{shen-etal-2025-autoclean}, augmentation (generating informative variants)~\citep{nguyen2025recycling}, and filtering (retaining task-relevant, high-quality samples)~\citep{wang2025ultrafinewebefficientdatafiltering,pang2025token}. Dolma~\citep{dolma} releases a 3-trillion-token English corpus alongside its open curation toolkit and intermediate-state analyses. DCLM~\citep{li2025datacomplmsearchgenerationtraining} provides a controlled benchmark for evaluating deduplication, filtering, and mixing across model scales from 412M to 7B parameters. AutoClean~\citep{shen-etal-2025-autoclean} uses LLM agents to automate cleaning workflows, while Recycling the Web~\citep{nguyen2025recycling} rewrites and recovers useful content from documents discarded by standard filters. Ultra-FineWeb~\citep{wang2025ultrafinewebefficientdatafiltering} introduces a lightweight verification strategy to estimate data impact efficiently and guide positive/negative filtering, and Token Cleaning~\citep{pang2025token} frames SFT curation at the token level via noisy-label detection. In adjacent data-management settings, AutoDCWorkflow~\citep{li2025autodcworkflowllmbaseddatacleaning} generates OpenRefine workflows for tabular data cleaning. Across these pipelines, rule-based heuristics provide a fast baseline against which model-based filtering must justify its added compute cost through improved coverage and downstream accuracy.

\paragraph{Prompt Design and the Annotation Boundary}\label{sec:Prompt Engineering}
Prompt design structures automated annotation by specifying task definitions, output schemas, and reference context; prompt-pattern catalogs and systematic surveys codify reusable templates~\citep{white2023promptpatterncatalogenhance,schulhoff2025promptreportsystematicsurvey}. When prompt-guided outputs are created, verified, and saved as persistent training labels, the operation belongs to Tier~2.

By contrast, inference-time prompting organizes context for a single query without altering a retained training set. Representative techniques include Chain-of-Table for dynamic tabular reasoning~\citep{wang2024chainoftableevolvingtablesreasoning}, Self-Refine for iterative output revision~\citep{NEURIPS2023_91edff07}, code prompting for structural reformulation~\citep{puerto-etal-2024-code}, demonstration ensembling and exemplar ordering~\citep{khalifa2023exploringdemonstrationensemblingincontext,brown2020languagemodelsfewshotlearners,lu-etal-2022-fantastically}, and metacognitive or logical prompting~\citep{wang2024metacognitivepromptingimprovesunderstanding,zhao-etal-2024-enhancing-zero}. Automated prompt optimizers such as PE2 and OPRO~\citep{ye-etal-2024-prompt,yang2024large} iteratively refine prompt templates using evaluated candidates and error histories, entering Tier~2 when the resulting prompts are deployed to generate and store labeled training data. Soft-prompt tuning~\citep{lester-etal-2021-power} operates orthogonally by optimizing continuous prompt embeddings rather than dataset membership.

\subsubsection{Synthesis}\label{synthesis}
\begin{figure}[tbp]
    \centering
    \includegraphics[width=\linewidth]{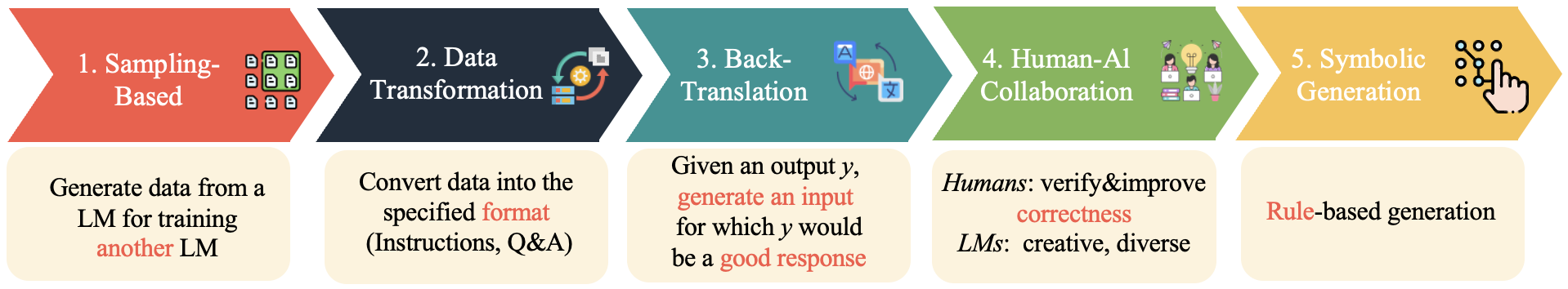}
    \caption{Representative data synthesis paradigms, which can be composed within an end-to-end construction pipeline.}
    \Description{Taxonomy diagram of data synthesis paradigms including sampling-based generation, data transformation, instruction backtranslation, human-AI collaboration, and symbolic generation.}
    \label{fig:generation}
\end{figure}

When manual annotation is scarce or costly, automated synthesis generates new training examples to expand task coverage or remediate observed model failures. Figure~\ref{fig:generation} outlines the primary synthesis families.

\paragraph{Sampling-Based Generation}\label{sec:Sampling-Based}
\begin{table*}[h]
\centering
\caption{Representative sampling-based methods for constructing synthetic training datasets. Numbered columns denote (1) teacher-output distillation, (2) seeded generation, and (3) generation without human-written seed examples.}
\label{tab:distil}
\small
\resizebox{\linewidth}{!}{
\begin{tabular}{lllcccl}
\toprule
\textbf{Method} & \textbf{Year} & \textbf{Key Mechanism} & \multicolumn{3}{c}{\textbf{Subcategory}} & \textbf{Domain} \\ \cmidrule{4-6}
 & & & \textbf{1} & \textbf{2} & \textbf{3} & \\ \midrule
Sequence-Level KD~\citep{kim-rush-2016-sequence} & 2016 & Translation & $\checkmark$ & & & Machine Translation \\
Self-Instruct~\citep{wang2022self} & 2023 & Question+Answer & & $\checkmark$ & & General Domain \\
Distilling Step-by-Step, Fine-tune-CoT~\citep{hsieh-etal-2023-distilling,ho-etal-2023-large} & 2023 & Question+CoT & $\checkmark$ & & & CoT Reasoning \\
Synthetic Data (Almost) from Scratch~\citep{li2024syntheticdataalmostscratch} & 2024 & Question+Answer & & & $\checkmark$ & General Domain \\
WizardLM~\citep{xu2023wizardlm} & 2024 & Question+Answer & & $\checkmark$ & & General Domain \\
Magpie~\citep{xu2024magpie} & 2025 & Question+Answer & & & $\checkmark$ & General Domain \\
AQuilt~\citep{AQuilt} & 2025 & Question+Answer & & & $\checkmark$ & Vertical Domain \\
Absolute Zero, Synthetic Data RL~\citep{zhao2025absolutezeroreinforcedselfplay,guo2025syntheticdatarltask} & 2025 & Tasks+Solutions & & & $\checkmark$ & RL \\
Condor~\citep{maosongcao-etal-2025-condor} & 2025 & Question+Answer & & & $\checkmark$ & General Domain \\ \bottomrule
\end{tabular}
}
\end{table*}

Sampling-based generation synthesizes instructions, responses, and reasoning traces via teacher distillation, seeded expansion, or seed-free generation (Table~\ref{tab:distil}). Because teacher outputs can propagate model biases and errors, downstream validation is required.

\textit{Knowledge Distillation.}
Distillation operates through two primary interfaces:
1) \textit{Distribution-Access Distillation}, where teacher token probabilities or logits supervise the student without requiring full weight access. MiniLLM optimizes reverse Kullback--Leibler divergence (KLD)~\citep{gu2023minillm}, Generalized Knowledge Distillation (GKD) supports multiple divergence objectives~\citep{agarwal2023gkd}, and OKD~\citep{okd} analyzes and enhances distribution transfer for autoregressive language models. Their online response-sampling policies govern training exposure (Tier~3, Section~\ref{sec:Strategy}), whereas saving generated outputs yields a reusable Tier-1/Tier-2 supervision dataset.
2) \textit{Black-Box Distillation}, where supervision is drawn exclusively from teacher-generated text sequences. Sequence-Level KD~\citep{kim-rush-2016-sequence} established sequence-level imitation, later extended to reasoning traces and distributional distillation~\citep{jung-etal-2024-impossible,yang2024self,wu2025aliceproactivelearningteachers}. Distilling Step-by-Step~\citep{hsieh-etal-2023-distilling} extracts LLM rationales as auxiliary multi-task supervision for compact models, and Fine-tune-CoT~\citep{ho-etal-2023-large} adapts sequence-level distillation specifically to chain-of-thought reasoning.

\textit{Generation from Minimal or No Seeds.}
1) \textit{Seeded Generation} expands a compact set of human-written examples. Self-Instruct~\citep{wang2022self} bootstraps broad instruction pools from a few hundred seeds; WizardLM~\citep{xu2023wizardlm} introduces Evol-Instruct to iteratively increase instruction complexity via added constraints and deeper reasoning steps; and dialogue-simulation pipelines further broaden coverage~\citep{finch-choi-2024-diverse}. TeaMs-RL~\citep{gu2024teamsrl} trains a reinforcement-learning policy over instruction transformations to build a retained SFT dataset.
2) \textit{Seed-Free Generation} eliminates human-written seed examples altogether. Absolute Zero~\citep{zhao2025absolutezeroreinforcedselfplay} synthesizes executable program/input/output tasks and validates them via execution before storing valid tasks in replay buffers. Synthetic Data RL~\citep{guo2025syntheticdatarltask} generates question--answer pairs from task specifications and retrieved knowledge. Magpie~\citep{xu2024magpie} exploits the implicit instruction distribution of aligned LLMs via minimal pre-query templates to elicit diverse instructions directly. Taxonomy-driven pipelines such as Synthetic Data (Almost) from Scratch~\citep{li2024syntheticdataalmostscratch} and Condor~\citep{maosongcao-etal-2025-condor} organize generation over structured concept hierarchies, while AQuilt~\citep{AQuilt} constructs vertical-domain SFT data directly from unlabeled domain corpora.

\paragraph{Data Transformation}\label{sec:Data Transformation}
Data transformation restructures existing corpora by rewriting prose, converting formats, or deriving supervision from structured knowledge.

\textit{Knowledge Graphs.}
Structured graphs provide rich relational scaffolds for diverse generation. SODA~\citep{kim-etal-2023-soda} contextualizes social commonsense graphs to distill broad multi-turn dialogues, Condor~\citep{maosongcao-etal-2025-condor} pairs World Knowledge Trees with self-reflection refinement to produce high-quality SFT data at scale, and MathAgent~\citep{yu-etal-2026-mathagent} adversarially evolves constraint graphs to synthesize high-complexity mathematical reasoning problems. By contrast, frameworks such as Tree-KG~\citep{niu-etal-2025-tree} apply LLMs to construct knowledge graphs for downstream applications rather than to produce LLM training corpora.

\textit{Document Rephrasing and Retrieval-Assisted Construction.}
Paraphrasing noisy web text into structured prose improves learnability at scale~\citep{maini-etal-2024-rephrasing}. MAmmoTH2~\citep{yue2024mammoth2scalinginstructionsweb} extracts and reformulates naturally occurring question--answer pairs from web pretraining corpora, while persona-driven synthesis~\citep{ge2025scalingsyntheticdatacreation} diversifies perspectives across billions of personas. Retrieval-assisted dataset construction, such as CRAFT~\citep{ziegler2024craft}, \citet{gandhi-etal-2024-better}, and ReAlign~\citep{fan-etal-2024-reformatted}, retrieves reference documents and transforms them into persistent training examples (Tier~2), distinct from query-time RAG that supplies transient context during inference (Tier~3).

\paragraph{Instruction Backtranslation}
Instruction backtranslation induces plausible instructions for existing responses or web passages, reversing the conventional prompt-to-response direction to create instruction-tuning pairs (Table~\ref{tab:Back-Translation}). Self-Alignment~\citep{li2024selfalignment} pairs a seed-trained backward model with model-scored self-curation; Back-and-Forth~\citep{nguyen-etal-2024-better} additionally rewrites document-grounded responses; LongForm~\citep{koksal-etal-2024-longform} preserves human-written passages with length-controlled templates; Safer-Instruct~\citep{shi-etal-2024-safer} constructs preference pairs via expert-model filtering; and Cycle-Instruct~\citep{shen2025cycleinstructfullyseedfreeinstruction} operates without seed pairs through dual self-training and cycle-consistency filtering. While backtranslation reduces manual prompt authoring, output fidelity still hinges on source corpus quality and automatic scoring accuracy.

\begin{table*}[t]
\centering
\caption{Instruction backtranslation and reverse-instruction methods, comparing construction mechanisms and reported quality controls. Linked section numbers reference the cited papers.}
\label{tab:Back-Translation}
\small
\begin{tabularx}{\linewidth}{@{}p{0.25\linewidth}XX@{}}
\toprule
\textbf{Method and source} & \textbf{Construction operation} & \textbf{Reported quality control} \\
\midrule
Self-Alignment~\citep{li2024selfalignment} (\href{https://arxiv.org/pdf/2308.06259v3\#page=2}{\S2.1}--\href{https://arxiv.org/pdf/2308.06259v3\#page=3}{2.3}) & Generate instructions for web-text responses using a seed-trained backward model. & Corpus preprocessing and model-scored pair selection. \\
Back-and-Forth~\citep{nguyen-etal-2024-better} (\href{https://aclanthology.org/2024.findings-emnlp.777.pdf\#page=2}{\S2}) & Generate instructions for web text, then rewrite the responses. & Model-scored filtering and response rewriting. \\
LongForm~\citep{koksal-etal-2024-longform} (\href{https://arxiv.org/pdf/2304.08460v3\#page=3}{\S3.1}) & Generate instructions for retained human-written passages. & Corpus selection, clustering, and output-length instruction templates. \\
Safer-Instruct~\citep{shi-etal-2024-safer} (\href{https://aclanthology.org/2024.naacl-long.422.pdf\#page=3}{\S3}) & Induce instructions from responses and construct preference pairs. & Automatic instruction filtering and expert-model generation and filtering. \\
Cycle-Instruct~\citep{shen2025cycleinstructfullyseedfreeinstruction} (\href{https://arxiv.org/html/2508.16100v1\#S3.SS2}{\S3.2}--\href{https://arxiv.org/html/2508.16100v1\#S3.SS5}{3.5}) & Generate pseudo-instructions and responses from unlabeled text via dual self-training. & Reconstruction-based training and optional cycle-consistency filtering. \\
\bottomrule
\end{tabularx}
\end{table*}

\paragraph{Human--AI Collaboration}\label{sec:Human-AI Collaboration}
Human--AI pipelines combine human task specification and adjudication of ambiguous cases with scalable model generation, evaluated via label accuracy, inter-annotator agreement, coverage, and downstream performance.

\textit{Self-Generation and Iterative Critique.}
1) \textit{Response Refinement:} SELF-ALIGN~\citep{sun2023principledriven} and SALMON~\citep{sun2024salmon} use concise human principles to steer self-aligned generation with minimal manual labeling, while SPIN~\citep{chen2024self} improves models through self-play fine-tuning. Self-refinement loops~\citep{ranaldi-freitas-2024-self} can serve either as runtime correction (Tier~3) or, when revised outputs are retained, as synthetic training supervision (Tier~2).
2) \textit{Multi-Agent and Reflective Generation:} Self-critiquing~\citep{self_critiquing} and AutoIF~\citep{dong2025selfplay} pair self-evaluation with iterative revision. Extending beyond single-model loops, Debate \& Reflect~\citep{zhou-etal-2025-debate} structures teacher--student debates into argument graphs distilled via tree-structured direct preference optimization (T-DPO), teaching students both correct answers and why specific reasoning paths dominate. SAND-Math~\citep{manem2025sandmathusingllmsgenerate} similarly combines self-play with difficulty calibration to synthesize challenging mathematical problems.

\textit{Error-Guided Generation.}
Error-guided synthesis targets observed model failures to construct focused training data:
1) \textit{General Weakness Remediation:} AutoDetect~\citep{cheng2024autodetect} deploys multi-agent probing to uncover capability gaps, APT~\citep{rao-etal-2025-apt} performs weakness-driven iterative preference learning, and SwS~\citep{liang2025swsselfawareweaknessdrivenproblem} synthesizes targeted RL problems from repeated failure cases~\citep{error_evolving,wang-etal-2023-lets}.
2) \textit{Mathematical Error Correction:} \citet{li-etal-2024-evaluating-mathematical} decompose mathematical error analysis into detection, first-error localization, classification, and correction; \citet{setlur2024rl} use incorrect synthetic traces via advantage-weighted RL rewards, achieving sample efficiency comparable to $8\times$ more positive examples; Self-Error Instruct~\citep{yu-etal-2025-self-error} clusters failure modes to synthesize generalized corrective data; Lemma~\citep{pan-etal-2025-lemma} generates error-and-reflection trajectories for self-correction; RISE~\citep{xu-etal-2025-subtle} injects subtle perturbations into key reasoning tokens to build hard preference pairs; DIAG~\citep{chen-etal-2026-diag} synthesizes targeted practice
from student failure traces to improve preference-pair yield; and PACE~\citep{rao-etal-2026-mining} replaces costly Best-of-$N$ mining with low-budget exploration, synthesizing preference pairs from failed attempts via corrective hindsight refinement and verification-guided filtering.

\paragraph{Symbolic and Executable Generation}\label{sec:Symbolic_Generation}
Verified generation constructs persistent examples from structured specifications and validates outputs through formal solvers or code executors. ProtoReasoning~\citep{he2025protoreasoningprototypesfoundationgeneralizable} builds generalizable reasoning supervision from abstract prototypes, while Absolute Zero~\citep{zhao2025absolutezeroreinforcedselfplay} validates self-proposed tasks via code execution before retaining them in training buffers; in evaluation, Com$^2$~\citep{xiong-etal-2025-com2} applies causal graphs to benchmark construction. These dataset-building pipelines are distinct from runtime neuro-symbolic workflows such as Logic-LM~\citep{pan-etal-2023-logic}, SymbCoT~\citep{xu-etal-2024-faithful}, and Aristotle~\citep{xu-etal-2025-aristotle}, which invoke external solvers during inference (Tier~3) unless their verified traces are saved for subsequent training. Because verification quality is bounded by specification and test coverage, rigorous pipelines track verifier versions, rejected candidates, and train--test template splits, validating generalization on unseen task families.

\subsection{Data Selection}\label{sec:Selection}

\begin{table*}[h]
\centering
\caption{Comparison of representative data selection methods for LLMs across taxonomy categories and lifecycle stages.}
\label{tab:selection}
\scalebox{0.68}{
\begin{tabular}{lllll}
\toprule
\textbf{Taxonomy} & \textbf{Stage} & \textbf{Methods} & \textbf{Year} & \textbf{Key Mechanism} \\ \midrule
\multirow{4}{*}{Surface-Level Heuristics} & SFT & Impossible Distillation & 2024 & Rule-based Similarity \\
 & SFT & DiverseEvol & 2023 & Model-based Similarity \\
 & SFT & QDIT, DEITA & 2024 & Model-based Similarity \\
 & SFT & Instag & 2023 & Semantic Tags \\\hline
\multirow{3}{*}{Loss Gradients} & SFT & LESS & 2024 & Influence Formulation \\
 & Pretrain & MATES & 2024 & Proxy Model \\
 & SFT & G-Vendi & 2025 & Proxy Model \\\hline
\multirow{2}{*}{Reward Models} & SFT / Eval & AlpaGasus; Prometheus 2 (scoring) & 2024 & Model-based Quality Judgment \\
 & SFT & LIFT & 2023 & Data Distribution \\\hline
\multirow{3}{*}{Metric} & SFT & LTD & 2023 & Embedding Clustering \\
 & SFT / Pretrain & GREATS (Tier-3 batch choice) & 2024 & Online Batch Utility \\
 & SFT & IFD & 2024 & Instruction-Following Difficulty \\\hline
\multirow{4}{*}{Composite Strategy} & SFT & LIMA & 2023 & Human Curation \\
 & SFT & MoDS & 2023 & Quality, Coverage, and Necessity \\
 & SFT & SelectIT & 2024 & Model Self-Assessment \\
 & Pretrain & Dataman & 2025 & Multi-Dimensional Scoring \\ \bottomrule
\end{tabular}
}
\end{table*}

\begin{figure}[tbp]
    \centering
    \includegraphics[width=\linewidth]{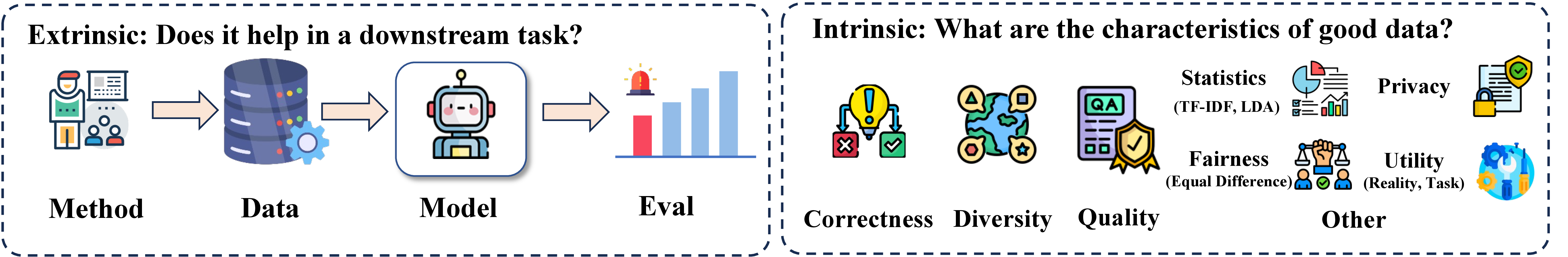}
    \caption{Core dimensions for evaluating and filtering synthetic and curated training data.}
    \Description{Diagram illustrating core data selection and filtering dimensions: diversity, model-conditional utility, quality, and composite strategies.}
    \label{fig:filter}
\end{figure}

Data selection prunes noisy or redundant samples so that training compute concentrates on high-value supervision. Because direct extrinsic evaluation of every candidate is infeasible at scale, pipelines rely on intrinsic and model-aware proxies spanning diversity, utility, and quality (Figure~\ref{fig:filter}; Table~\ref{tab:selection}). Selection also applies to specialized regimes: IDEAL~\citep{zhang2024ideal} uses influence propagation on a similarity graph to select unlabeled examples for annotation into a demonstration pool (Tier~2), from which query-time retrieval later selects in-context examples (Tier~3); similarly, LADM~\citep{chen2025ladm} scores long-range span dependencies via a compact attention model to retain informative long-context documents for continual pretraining.

\subsubsection{Diversity}\label{sec:diversity}
Diversity selection mitigates redundancy and broadens task coverage across both pretraining and SFT, with optimal weighting between diversity and quality depending on the task and selection budget~\citep{bukharin-etal-2024-data,xia2024less}. Surface-level and semantic heuristics identify overlapping samples efficiently: Impossible Distillation~\citep{jung-etal-2024-impossible} filters near-duplicates via ROUGE-L, DiverseEvol~\citep{wu2023self}, QDIT~\citep{bukharin-etal-2024-data}, and DEITA~\citep{liu2024what} prune redundancy in embedding space, and Instag~\citep{lu2023instag} uses semantic tags to preserve topical breadth. In multilingual settings, LexMatcher~\citep{yin2024lexmatcher} retrieves parallel translation examples indexed by bilingual dictionary senses and supplements rare senses with synthetic examples to build a persistent fine-tuning corpus.

\subsubsection{Model-Conditional Utility}\label{sec:utility}
Rather than measuring intrinsic corpus properties, gradient- and influence-based methods estimate a sample's marginal utility for a specific target model and objective. LESS~\citep{xia2024less} selects targeted instruction-tuning subsets via low-rank gradient similarity, MATES~\citep{MATES} trains a proxy data-influence model for pretraining selection, and G-Vendi~\citep{prismatic-synthesis} uses model-induced gradient statistics. When these scores determine which examples are retained in the training set, the operation belongs to Tier~2 even if updated periodically; modifying only sampling probabilities over a fixed pool belongs to Tier~3. By comparison, D4~\citep{tirumala2023d} deduplicates and diversifies pretraining corpora in embedding space to alter corpus membership before evaluating repeated exposure. Across utility-based methods, proxy-to-target transfer depends closely on model family, task alignment, and evaluation distribution.

\subsubsection{Quality}\label{sec:Quality}
Quality filtering removes corrupted, inaccurate, or low-signal samples, trading off the fine-grained discrimination of model-based judges against the linear scalability of metric-based filters.

\textit{1) Reward Models and Evaluators.}
Prometheus~2~\citep{kim2024prometheus} releases both a Preference Collection and an open evaluator for feedback generation, while AlpaGasus~\citep{anonymous2024alpagasus} applies LLM-based quality scores to prune instruction-tuning datasets. Without relying on external LLM judges, LIFT~\citep{xu2023rethinkinginstructionqualitylift} broadens distributional coverage over high-quality subspaces while removing redundancy. However, aggressive quality filtering carries coverage risks: TuluTalk~\citep{djuhera2025tulutalk} shows that filtering instruction pools solely by quality ratings can degrade coding and instruction-following performance, showing why pipelines must monitor task coverage alongside scalar quality scores.

\textit{2) Metric-Based Selection.}
Explicit metrics enable fast, interpretable pruning. LTD~\citep{chen2023maybe05dataneeded} applies embedding-based coreset selection for task-specific tuning, while IFD~\citep{li-etal-2024-quantity} estimates instruction-following difficulty using a lightly warm-started model to identify informative samples. In online settings, GREATS~\citep{GREATS} selects each training batch using Taylor-approximated objective gains, which is Tier-3 batch scheduling rather than offline subset pruning. Similarly, correctness-based rejection sampling retains verified responses as Tier-2 supervision (as in DeepSeek-R1's SFT collection stage), distinct from correctness rewards used purely for RL policy updates~\citep{guo2025deepseek}.

\subsubsection{Composite Strategies}\label{sec:composite}
Because neither diversity nor quality alone suffices, composite frameworks optimize multiple criteria jointly. LIMA~\citep{zhou2023lima} demonstrated the potency of small, manually curated instruction sets; MoDS~\citep{du2023modsmodelorienteddataselection} combines quality, coverage, and necessity; SelectIT~\citep{liu2024selectit} uses a model's own uncertainty across prompt granularities for self-selection; and Dataman~\citep{peng2025dataman} scores pretraining documents across multiple explicitly defined quality dimensions.

\subsection{Summary: Creation and Selection Trade-offs}

\subsubsection{Distillation Interfaces and Objectives}
Distribution-access distillation (e.g., MiniLLM~\citep{gu2023minillm}, GKD~\citep{agarwal2023gkd}, CoRD~\citep{chen2026cordcoupledrolloutsblind}) supervises the student with teacher token probabilities via reverse KLD or generalized divergences, with online sampling policies controlling response exposure (Section~\ref{sec:Strategy}). Black-box rationale distillation (e.g., Distilling Step-by-Step~\citep{hsieh-etal-2023-distilling}, Fine-tune-CoT~\citep{ho-etal-2023-large}) instead constructs reusable text supervision datasets. Selecting between the two depends primarily on teacher API access, compute constraints, and whether reusable offline datasets are required.

\subsubsection{The Autonomy Frontier and Human Curation}
As synthesis pipelines evolve from seeded mutation toward self-play and automated data flywheels, per-example manual annotation declines markedly, while human effort concentrates on task specifications, annotation rubrics, verifier construction, admissible-action constraints, adversarial test suites, and auditing of ambiguous edge cases. Modern data creation thus shifts from \textbf{instance-level labeling toward system-level specification and verification}.

\subsubsection{Symbolic Grounding versus Statistical Fluency}
Integrating formal solvers or code executors into generation pipelines~\citep{he2025protoreasoningprototypesfoundationgeneralizable,zhao2025absolutezeroreinforcedselfplay} strengthens correctness whenever reliable task specifications and test suites exist. Because executable checks certify only the tested properties~\citep{wang2026conservativefirst} rather than full natural-language faithfulness or out-of-template generalization, independent validation on unseen task families is required.

\subsubsection{From Intrinsic Quality to Model-Conditional Utility}
Recent gradient-, influence-, uncertainty-, and error-driven selection methods reframe data value from an intrinsic, static property of a corpus to \textbf{model-conditional utility}: a relation between an example and the target model's current state. Surface and embedding heuristics remain indispensable at web scale for inexpensive noise and duplicate removal, whereas model-aware selectors target active capability gaps at higher compute cost and with greater sensitivity to noisy, high-loss outliers. Static and model-aware filtering therefore function as complementary stages rather than mutually exclusive paradigms.

\subsubsection{Finite Data and Recursive Synthetic Training}
When unique human text is constrained, effective token budgets must distinguish fresh samples from repeated exposures. \citet{revisionMuennighoff2023} show that repeated pretraining tokens yield diminishing returns, motivating explicit reporting of unique-token coverage and epoch counts alongside matched-compute baselines. Likewise, synthetic expansion does not automatically substitute for independent real data: \citet{revisionShumailov2024} document model collapse under recursive replacement with synthetic outputs, whereas \citet{revisionGerstgrasser2024} demonstrate that accumulating synthetic data alongside retained real data avoids collapse in their studied regimes. Preserving trusted real-data anchors, tracking generator lineage and mixture shares, and auditing tail coverage and diversity across generations are therefore critical safeguards.

\subsubsection{Evidence-Informed Decision Matrix}
Table~\ref{tab:creation_selection_synthesis} summarizes the mechanisms, prerequisites, risks, and engineering guidance across major Tier-2 creation and selection paradigms.

\begin{table*}[t]
\centering
\footnotesize
\caption{Comparison of data creation and selection methods, detailing operational requirements, risks, and engineering guidance. Linked section numbers reference the DeepSeek-R1 report.}
\label{tab:creation_selection_synthesis}
\def\arraystretch{1.25}
\begin{tabularx}{\textwidth}{X >{\RaggedRight\arraybackslash}X >{\RaggedRight\arraybackslash}X >{\RaggedRight\arraybackslash}X >{\RaggedRight\arraybackslash}X}
\toprule
\textbf{Method} & \textbf{Mechanism} & \textbf{Requirements} & \textbf{Main Risks} & \textbf{Engineering Guidance} \\
\midrule
\textbf{Teacher-Response Construction}~\citep{guo2025deepseek} (\href{https://arxiv.org/html/2501.12948v1\#S2.SS3.SSS3}{\S2.3.3} and \href{https://arxiv.org/html/2501.12948v1\#S2.SS4}{\S2.4}) & Collect and filter teacher-generated responses for student fine-tuning. & Teacher access and representative prompt pools. & Teacher errors and restricted coverage. & Validate retained supervision and benchmark student generalization on held-out tasks. \\
\addlinespace[0.3em]
\textbf{Low-Annotation Generation}~\citep{xu2024magpie,zhao2025absolutezeroreinforcedselfplay} & Template-driven synthesis or executable self-play. & Capable generator or reliable execution environment. & Generator bias and verifier blind spots. & Track data provenance and generation lineage; audit samples independently. \\
\addlinespace[0.3em]
\textbf{Verified Generation}~\citep{he2025protoreasoningprototypesfoundationgeneralizable,zhao2025absolutezeroreinforcedselfplay} & Structured task construction paired with formal or executable checks. & Formalizable tasks or executable test suites. & Underspecified tasks or incomplete verifiers. & Evaluate on unseen task families and re-verify transformed examples. \\
\addlinespace[0.3em]
\textbf{Utility Selection}~\citep{xia2024less,MATES} & Gradient similarity or learned influence estimation. & Defined target objective and calibrated scoring proxy. & Scoring overhead and proxy--target mismatch. & Benchmark against random and heuristic selection under matched compute budgets. \\
\bottomrule
\end{tabularx}
\end{table*}

\section{Data Ingestion Strategies: Temporal Scheduling and Runtime Information Use}\label{sec:Strategy}

Following data creation and selection, Tier~3 governs how available information is exposed to the model during training and inference. Training-time strategies regulate batch composition, source mixtures, ordering, and replay, whereas runtime strategies control retrieval, observation acquisition, and candidate selection. Pure optimization mechanisms (such as learning-rate schedules, loss regularizers, or parameter-efficient adapters) operate alongside these ingestion decisions without directly altering data exposure.

\begin{figure}[tbp]
    \centering
    \includegraphics[width=0.75\linewidth]{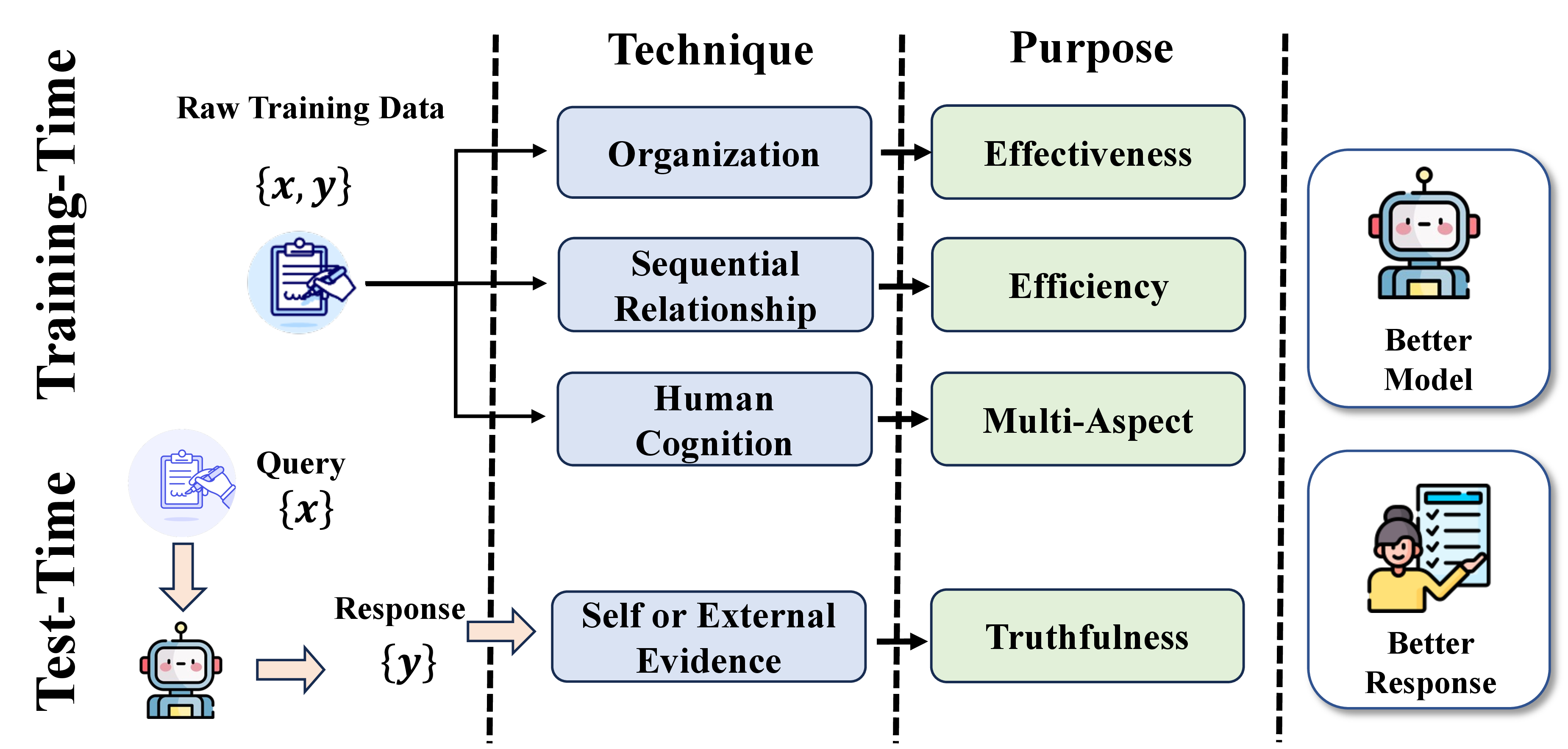}
    \caption{Overview of data ingestion strategies across training and inference. Training-time strategies organize, sequence, and balance learning signals to improve effectiveness and efficiency, while runtime strategies incorporate self-generated or external evidence to strengthen response truthfulness.}
    \Description{Diagram summarizing data ingestion strategies across training-time organization and scheduling and runtime evidence acquisition.}
    \label{fig:training}
\end{figure}

Industrial recipes illustrate diverse Tier-3 designs. Llama~3.1 combines empirically tuned source mixtures with long-context training, late-stage upsampling, and iterative SFT/DPO (Llama~3 report, \href{https://arxiv.org/pdf/2407.21783v3\#page=6}{\S3.1.2}, \href{https://arxiv.org/pdf/2407.21783v3\#page=14}{\S3.4}, and \href{https://arxiv.org/pdf/2407.21783v3\#page=17}{\S4.1.6})~\citep{dubey2024llama}. DeepSeek-V3 applies document packing and staged context extension (DeepSeek-V3 report, \href{https://arxiv.org/pdf/2412.19437v2\#page=21}{\S4.1} and \href{https://arxiv.org/pdf/2412.19437v2\#page=23}{\S4.3})~\citep{deepseekv3}, while DeepSeek-R1 orchestrates cold-start SFT, reasoning RL, further SFT, and final RL (DeepSeek-R1 report, \href{https://arxiv.org/html/2501.12948v1\#S2.SS3}{\S2.3})~\citep{guo2025deepseek}. Figure~\ref{fig:training} summarizes how training-time scheduling and runtime evidence acquisition complement each other across the lifecycle.

\subsection{Efficiency and Effectiveness}\label{sec:eff_effect}
Training-time ingestion strategies optimize sample efficiency and downstream capability by controlling batch structure, domain mixtures, and exposure schedules.

\subsubsection{Sample-Centric Strategies}\label{sec:sample_centric}
Sample-centric strategies govern how existing supervision is grouped and weighted during optimization, distinguishing between context organization and source mixing.

\textit{1) Batch and Context Organization.}
Sequence packing determines which documents share a training context window~\citep{dong-etal-2025-threshold}, while CommonIT groups semantically related instructions within mini-batches~\citep{commonIT}. Both organize existing examples without modifying the underlying dataset. Related conditioning methods operate on distinct axes: Persona-Plug~\citep{liu-etal-2025-llms} encodes user history into learned embeddings rather than selecting raw records, system-message preference conditioning~\citep{lee2024aligning} modulates runtime prompts separately from pair construction, and rejection filtering or error injection (e.g., RFT/RAFT~\citep{dong2023raft,deepseekv2}, SeaPO~\citep{rao-etal-2025-seapo}) create retained Tier-2 supervision whose subsequent scheduling belongs to Tier~3.

\textit{2) Sample Mixing.}
Calibrating mixture ratios across heterogeneous domains balances broad linguistic competence against specialized depth. DoReMi~\citep{xie2023doremi} estimates domain weights via a smaller proxy model and applies the resulting static mixture to target-model pretraining. Predictive selection~\citep{shum2025predictive}, QuaDMix~\citep{liu2025quadmixqualitydiversitybalanceddata}, and SampleMix~\citep{xi2025samplemix} jointly examine subset retention (Tier~2) and sampling weights (Tier~3). In online distillation, MiniLLM~\citep{gu2023minillm} samples responses from a teacher--student token mixture and GKD~\citep{agarwal2023gkd} blends on-policy student generations with static dataset responses, separating the exposure policy (Tier~3) from the divergence loss. These mixing policies complement corpus preparation pipelines such as D4~\citep{tirumala2023d}, Qwen2.5-Math~\citep{yang2024qwen25mathtechnicalreportmathematical}, and web-recycling~\citep{nguyen2025recycling}, whereas parameter-level model merging lies outside data operations. During domain adaptation, incorporating general-data replay alongside specialist corpora helps mitigate forgetting and should be validated across both retained and target benchmarks.

\subsubsection{Training Pipeline Optimization}\label{sec:train_efficiency}
Pipeline optimization determines which data sources are active at each training phase and how examples are sequenced or revisited over time.

\textit{1) Mid-Training.}
Mid-training introduces curated instruction, long-context, or reasoning mixtures between broad pretraining and post-training specialization~\citep{zhang2025largescalediversesynthesismidtraining,wang2025octothinkermidtrainingincentivizesreinforcement,wei2025swerladvancingllmreasoning}. Phi~\citep{abdin2024phi}, MiniCPM~\citep{hu2024minicpmunveilingpotentialsmall}, and OLMo~2~\citep{olmo20242} document diverse intermediate and late-pretraining recipes combining high-quality data upsampling with learning-rate annealing. OctoThinker~\citep{wang2025octothinkermidtrainingincentivizesreinforcement} and RA3~\citep{zhang2025learningreasonactionabstractions} further examine how mid-training data composition shapes downstream reasoning and RL dynamics, complementing the multi-stage recipes reported for systems such as DeepSeek-R1~\citep{guo2025deepseek}.

\textit{2) Multi-Stage Training.}
Multi-stage pipelines pair curriculum learning with strategic replay to build complex capabilities incrementally while curbing catastrophic forgetting.

\textit{Curriculum Learning.}
Rather than uniform random shuffling, curriculum methods sequence examples by difficulty or learnability. Kimi~k1.5~\citep{team2025kimi} applies progressive difficulty sampling during RL, while Light-R1~\citep{wen2025lightr1curriculumsftdpo} combines decontaminated, difficulty-filtered mathematical supervision with a staged SFT--SFT--DPO schedule. At the sample and distribution levels, DELT~\citep{dai2025dataefficacylanguagemodel} pairs learnability and quality scoring with Folding Ordering; DUMP~\citep{wang2025dumpautomateddistributionlevelcurriculum} adapts domain sampling probabilities via advantage-based learnability and an upper-confidence-bound policy; VCRL~\citep{jiang2025vcrlvariancebasedcurriculumreinforcement} uses rollout reward variance to calibrate RL difficulty; SAI-DPO~\citep{rao-etal-2026-dynamic} dynamically recalibrates iterative preference sampling via knowledge semantic alignment and self-aware difficulty estimation; and taxonomic curricula order instructions by linguistic or educational progression~\citep{ranaldi-etal-2024-language,lee-etal-2024-instruction}. SaeRL~\citep{jing2026saerl} uses sparse-autoencoder features to filter mathematical examples (Tier~2) before ordering and batch-mixing them by estimated difficulty (Tier~3). Similar adaptive sampling curricula have also been explored in diffusion model distillation~\citep{tian2026curvatureadaptiveconsistencyflowmatching}.

\textit{Replay Strategies.}
Replay governs the scheduled reuse of prior data during continual training. InsCL~\citep{wang-etal-2024-inscl} selects rehearsal examples using Wasserstein distance in instruction space, and DMT~\citep{dong2023abilities} coordinates multistage task mixtures to preserve specialized skills during general alignment. In one-pass pretraining, \citet{liao-etal-2025-exploring} document example-level forgetting and show that lightweight memory replay and careful ordering substantially alleviate degradation. By contrast, SDFT~\citep{yang2024self} generates a self-distilled dataset (Tier~2) to bridge distributional gaps before subsequent mixing or replay.

\subsection{Capability Alignment Strategies}\label{sec:Multi-Aspect}
Capability alignment strategies regulate data exposure during post-training and inference to translate parametric knowledge into reliable, controllable behavior.

\subsubsection{Data Exposure in Preference Learning and Verifiable-Reward RL}\label{sec:preference_rl_data}
Preference learning trains on prompts paired with comparative or binary judgments, where data provenance, annotation criteria, and disagreement logging define supervision quality while mixing and replay govern exposure, alongside optimization choices such as LoRA, KL penalties, SimPO, KTO, and function-vector regularization.

Verifiable-reward RL pairs prompts with checkable targets or executable test suites, logging prompts, verifiers, rollouts, and outcome scores. DeepSeek-R1 employs rule-based rewards for answer accuracy, code execution, and formatting, complemented by a generative judge during later SFT collection~\citep{guo2025deepseek}. Effective data management in verifiable RL separates pool preparation (Tier~2: deduplication, benchmark decontamination, test validation, and rollout filtering) from effort allocation (Tier~3: difficulty sampling, rollout budgeting, and prompt reuse). As illustrated by VCRL~\citep{jiang2025vcrlvariancebasedcurriculumreinforcement}, overly easy prompts yield weak gradient signal while unsolvable prompts produce all-failure batches, making acceptance rate, difficulty coverage, and held-out accuracy more informative diagnostics than training reward alone. However, similar success rates and reward variances can mask substantial differences in learning speed due to the underlying task structure \citep{chen2026matchedoutcomeparadoxminimaxtopologies}. Because verifier reliability bounds learning quality (incomplete test suites can pass flawed code and format rules can be gamed), robust pipelines pair reliable verifiers with capability-guided example expansion such as CDS~\citep{zhao-etal-2025-cds}.

\subsubsection{Truthfulness and Consistency}\label{sec:Test-Time}
Once model weights are frozen, ingestion strategies continue at inference time by controlling which external passages, environment observations, or generated candidate trajectories inform the final answer.

\textit{1) Consistency and Verifier-Guided Selection.}
Mitigating hallucinations at test time often relies on multi-path aggregation and verification. Self-Consistency~\citep{wang2023selfconsistencyimproveschainthought} aggregates majority answers across sampled reasoning paths, Universal Self-Consistency (USC)~\citep{chen2023universalselfconsistencylargelanguage} uses the LLM itself to judge semantic consensus in open-ended tasks, and Multi-Agent Debate~\citep{du2024improvin} refines factuality through iterative inter-agent critique. Generative Verifiers~\citep{zhang2025generativeverifiersrewardmodeling} unify generation and verification under next-token prediction, while Self-Certainty~\citep{kang2025scalablebestofnselectionlarge} estimates candidate reliability directly from output distributions without external reward models. Within our taxonomy, applying verifier or confidence scores to select candidates governs runtime information consumption (Tier~3), whereas training the verifier or calibrating reasoning-step boundaries (e.g., MMBoundary~\citep{he2025mmboundaryadvancingmllmknowledge}) prepares the underlying model.

\textit{2) Retrieval and Context Selection.}
Retrieval-augmented generation (RAG)~\citep{revisionLewis2020RAG} spans all three tiers: the document store and index form Tier-1 resources; chunking, deduplication, index updates, and retrieval-conditioned training examples belong to Tier~2; and query formulation, retrieval triggering, top-$k$ budgeting, reranking, and passage selection constitute Tier-3 runtime decisions. Fixed retrieval can introduce irrelevant context, while indiscriminate memory use can increase computational costs and degrade task performance~\citep{liu2026sedm}. Adaptive policies such as Self-RAG~\citep{revisionAsai2024SelfRAG} and Rowen~\citep{ding2025rowenadaptiveretrievalaugmentedgeneration} trigger retrieval selectively based on self-reflection or consistency signals. Hybrid pipelines integrate training and runtime layers: HAT~\citep{song-etal-2024-rag} builds hallucination-aware supervision, while SEER~\citep{zhao2024seer} combines evidence-preference training (\S3.1--\S3.3) with query-time evidence extraction (\S2.1). Common failure modes include missing or stale documents, poor chunk boundaries, and ignored evidence; rigorous evaluation therefore separates retrieval recall and freshness from answer accuracy and citation grounding under matched latency and context budgets. Conformal wrappers such as TRAQ~\citep{li-etal-2024-traq} provide calibrated coverage guarantees under explicit calibration assumptions.

\textit{3) Candidate Selection and the Decoding Boundary.}
Self-consistency and verifier-guided search~\citep{wang2023selfconsistencyimproveschainthought,zhang2025generativeverifiersrewardmodeling} allocate inference compute across candidate reasoning traces, though majority consensus can still reinforce correlated errors when independent evidence is lacking. By contrast, token-level decoding interventions such as DoLa~\citep{chuang2024dola} and context-aware decoding (CAD)~\citep{shi-etal-2024-trusting} reweight output logits without making a retrieval or candidate-acquisition decision, placing them as adjacent decoding mechanisms outside Tier~3.

\subsection{Summary: Temporal and Scheduling Methodologies}

\subsubsection{Mixture Choice and Retained Capabilities}
Static mixtures provide strong, reproducible baselines, while proxy-learned weights (e.g., DoReMi~\citep{xie2023doremi}) offer gains when proxy signals transfer reliably to the target scale. Evaluating adaptive mixtures requires accounting for proxy compute alongside target performance, and replay studies~\citep{wang-etal-2024-inscl,dong2023abilities} emphasize tracking retained general capabilities alongside domain adaptation.

\subsubsection{Curriculum and Late-Stage Annealing}
Curricula modulate exposure using explicit difficulty or learnability signals~\citep{wang2025dumpautomateddistributionlevelcurriculum,jiang2025vcrlvariancebasedcurriculumreinforcement}, distinct from offline complexity filtering. Late-stage annealing, which combines learning-rate decay with high-quality source upsampling as reported in Llama~3.1 (\S3.1.3 and \S3.4.3)~\citep{dubey2024llama}, requires validating both mixture composition and annealing duration across general, specialist, and downstream adaptation tasks.

\begin{table*}[t]
\centering
\footnotesize
\caption{Comparison of data sampling, scheduling, and runtime selection strategies, detailing requirements, risks, and engineering guidance. The linked section number references The Llama~3 Herd of Models report.}
\label{tab:strategy_scheduling_matrix}
\def\arraystretch{1.35}
\begin{tabularx}{\textwidth}{X >{\RaggedRight\arraybackslash}X >{\RaggedRight\arraybackslash}X >{\RaggedRight\arraybackslash}X >{\RaggedRight\arraybackslash}p{3.0cm}}
\toprule
\textbf{Method} & \textbf{Mechanism} & \textbf{Requirements} & \textbf{Main Risks} & \textbf{Engineering Guidance} \\
\midrule
\textbf{Mixture Weighting}~\citep{xie2023doremi} & Estimate domain sampling weights via a smaller proxy model. & Multi-domain pretraining with proxy-to-target transferability. & Proxy training overhead and poor scale transfer. & Compare learned and fixed mixtures under matched target compute. \\
\addlinespace[0.4em]
\textbf{Learnability Curriculum}~\citep{wang2025dumpautomateddistributionlevelcurriculum,jiang2025vcrlvariancebasedcurriculumreinforcement} & Prioritize examples via difficulty scores or reward variance. & Tasks with a reliable, measurable difficulty signal. & Signal miscalibration and narrowed task coverage. & Evaluate across stratified difficulty splits and verify retention of earlier skills. \\
\addlinespace[0.4em]
\textbf{Late-Stage Annealing}~\citep{dubey2024llama} (\href{https://arxiv.org/pdf/2407.21783v3\#page=15}{\S3.4.3}) & Combine learning-rate decay with high-quality source upsampling. & Late pretraining phase with held-out validation sets. & Uneven gains across tasks and overfitting to upsampled domains. & Tune annealing duration and mixture ratios via held-out validation. \\
\addlinespace[0.4em]
\textbf{Runtime Information Selection}~\citep{revisionAsai2024SelfRAG,wang2023selfconsistencyimproveschainthought} & Adaptive retrieval and verifier-guided candidate selection. & Queries benefiting from external evidence or multi-path search. & Inference latency, missing evidence, and correlated errors. & Benchmark accuracy and citation grounding under matched compute and context budgets. \\
\bottomrule
\end{tabularx}
\end{table*}

\subsubsection{From Offline Recipes to Online Inference Strategy}
Data ingestion no longer terminates when parameter updates end: query-time retrieval allocates external context budgets, while verifier-guided search selects which generated reasoning trajectories or environment observations shape the output. Table~\ref{tab:strategy_scheduling_matrix} synthesizes the requirements, risks, and engineering guidance across both training-time and runtime Tier-3 strategies.

\section{Cross-Tier Synthesis: What the Lifecycle View Reveals}

Viewing datasets, synthesis, selection, training schedules, and agent environments through a unified three-tier lens exposes four structural shifts that remain fragmented when each stage is studied in isolation.

First, \textbf{data value is increasingly model-conditional}. Early curation pipelines optimized static corpus attributes such as cleanliness, deduplication, and heuristic quality. Modern selection, curriculum, and mixing methods instead condition exposure on loss, gradients, uncertainty, observed errors, or current model competence, evaluating whether a sample is informative for a specific model at its current training stage rather than in isolation.

Second, \textbf{automated synthesis relocates human expertise}. As data creation progresses from manual annotation to teacher distillation, self-play, and autonomous feedback loops, human effort shifts from instance-level labeling to task specifications, verification criteria, environment design, and governance. The primary bottleneck accordingly moves from annotation throughput to the fidelity of specifications and evaluators.

Third, \textbf{agentic systems expand the scope of data substrates}. Whereas conventional LLM training relies on static stored corpora, modern agentic workflows treat executable environments as dynamic data-producing infrastructure that generates tasks, observations, failures, recovery paths, and verifiable rewards on demand. Data engineering therefore covers both curating records and designing and validating the environments that produce them.

Fourth, \textbf{data optimization extends past parameter training into inference}. Curricula and mixtures govern information ingestion while weights are updated; adaptive retrieval, candidate search, and verification govern information ingestion after weights are frozen. Both address the same lifecycle decision: determining what information a model consumes, when it consumes it, and at what computational cost.

Together, these shifts reframe data-centric LLM development from assembling a static corpus to jointly designing substrates, transformations, and adaptive information-use policies across the full model lifecycle.

\section{Future Trends}

Building on the three-tier lifecycle synthesis, we highlight open research directions across data resources and governance, creation and selection, and ingestion strategies.

\subsection{Data Resources and Governance}

\subsubsection{Domain-Specific Data Scarcity}
As shown in Sections~\ref{sec:Application} and~\ref{synthesis}, specialized domains such as formal reasoning, safety, and tool use still rely on manually curated or model-augmented corpora that are orders of magnitude smaller than general web text. Structured task synthesis offers a promising avenue for expanding coverage under domain constraints. For instance, WebSailor constructs challenging web information-seeking queries in SailorFog-QA through subgraph sampling and controlled information obfuscation (\S3.1)~\citep{li2025websailornavigatingsuperhumanreasoning}. Extending these graph- and structure-driven construction methods to low-resource languages or scientific (e.g., quantum field theory~\citep{liu2026llmsqft}) and clinical domains requires reliable domain-specific verification. Adjacent multimodal reasoning domains, such as autonomous driving~\citep{zeng2025FSDrive}, similarly require extending data-centric lifecycle frameworks beyond text.

\subsubsection{Cross-Domain Data Reutilization}
The reasoning traces, symbolic derivations, and tool-use trajectories cataloged in Tables~\ref{tab:math_benchmark}--\ref{tab:agent_synthetic} encode transferable problem-solving structures. Future work can systematically adapt these structural primitives across domains (for example, transferring multi-step verification patterns from code and mathematics to scientific analysis or enterprise workflows) while preserving target-domain semantics and constraints.

\subsubsection{Data Sensitivity and Privacy}
Constructing training data in regulated domains requires jointly optimizing task utility and formal privacy guarantees. Promising directions combine access controls, differential privacy mechanisms, and empirical memorization audits with factual validation. For example, DP-LLMTGen decouples format learning on random tabular templates from differentially private adaptation on real records before sampling synthetic rows~\citep{tran2024dpllmtgen}, operating under the assumption that schema metadata and numerical ranges are public. Making such threat-model assumptions explicit and evaluating both residual leakage and downstream utility are essential for trustworthy private synthesis.

\subsection{Data Creation and Selection}

\subsubsection{Agent Pipelines for Iterative Data Improvement}
Although annotation, generation, and selection are analyzed separately in Section~\ref{sec:method}, emerging systems increasingly integrate them into closed-loop pipelines. In such architectures, models diagnose their own failure modes (building on error-guided methods in Section~\ref{sec:Human-AI Collaboration}), synthesize targeted examples for underrepresented edge cases, and adapt filtering criteria across iterations. Recent autonomous research agents such as Deep Research~\citep{li2025websailorv2bridgingchasmproprietary} illustrate the potential of agentic orchestration in complex information-gathering workflows.

More broadly, the generation, filtering, and reuse cycle in Section~\ref{sec:Strategy} can be closed into an autonomous data flywheel that begins with seed data, trains an initial model, collects interaction feedback during deployment, synthesizes harder targeted cases, and retrains iteratively. While early seed-based loops (Section~\ref{sec:Sampling-Based}) reduce dependence on manual annotation, unguarded feedback loops risk amplifying model errors, sampling bias, and reward misspecification, which requires independent verification and human oversight.

\subsubsection{Multi-Source Synthesis}
Existing structured synthesis pipelines typically draw from a single auxiliary source, such as social commonsense graphs in SODA~\citep{kim-etal-2023-soda} or world knowledge trees in Condor~\citep{maosongcao-etal-2025-condor}. Integrating heterogeneous sources (combining web text, structured knowledge bases, code repositories, and interaction logs) requires provenance tracking, conflict resolution, and cross-source consistency checks.

\subsubsection{Human--AI Collaboration}
Human expertise is still required to adjudicate ambiguous examples~\citep{xu-etal-2025-subtle} and audit synthetic outputs alongside scalable model-based evaluators such as Prometheus~2~\citep{kim2024prometheus}. Effective collaborative platforms require clear annotation guidelines and structured disagreement logging so that human and model signals can be separated and converted into reliable supervision. When user interaction logs are used as feedback data, governance mechanisms (including informed consent, access controls, data deletion, federated learning, and differential privacy) are required to protect user privacy.

\subsubsection{Cross-Modal Knowledge Utilization}
While Section~\ref{sec:math} notes visually grounded mathematics and chart question answering, most data-centric LLM methodologies remain text-centric. Extending the lifecycle framework to invoices, technical diagrams, scanned documents, and slide decks requires unified multimodal representations alongside scalable pipelines for cross-modal alignment, filtering, deduplication, and contradiction detection. A central research goal is ensuring that multimodal supervision supports generalizable cross-modal reasoning rather than narrow perception shortcuts, addressing persistent cross-modal reasoning limitations exposed by prompt probing~\citep{qi2023limitation}.

\subsubsection{Data Efficiency}
Frontier model development still relies on massive token budgets across training stages~\citep{qwen}, incurring substantial computational and environmental costs while leaving limited margin for trial-and-error data experiments~\citep{lambert2024t}. Evidence in Section~\ref{sec:train_efficiency} indicates that curriculum design, mid-training, and strategic replay can meaningfully improve token efficiency. Scaling these practices requires systematic small-model pilot protocols~\citep{xie2023doremi} paired with scaling-aware validation, information-density profiling, and predictive data selection (Section~\ref{sec:Quality}) to balance the tension between synthetic scale and filtering strictness before committing to full-scale runs.

\subsubsection{Length-Aware Data Synthesis and Selection}
Excessively verbose chain-of-thought and tool-use trajectories degrade readability and inflate inference latency. Integrating intent--length joint modeling directly into synthesis and selection pipelines, or combining sequential revision with reflection-aware rewards as in REA-RL~\citep{deng2026rearl}, offers a principled alternative to post-hoc truncation, aligning output length with task complexity and eliminating overthinking-induced redundancy~\citep{sui2025stop} without sacrificing reasoning fidelity.

\subsubsection{Model-Aware Filtering}
Combining capability diagnostics~\citep{rao-etal-2025-seapo} and automated error analysis~\citep{cheng2024autodetect} enables filtering criteria to evolve alongside model competence. Designing stable adaptive filters requires balancing targeted weakness remediation against the risk of overfitting noisy, high-loss examples or eroding broad task coverage.

\subsection{Data Ingestion Strategies}

\subsubsection{Unified Post-Training}
Bridging supervised fine-tuning and reinforcement learning offers a direct path to unifying offline and online supervision. Recent methods such as SRFT~\citep{fu2025srftsinglestagemethodsupervised} integrate SFT and RL via entropy-aware weighting, while LUFFY~\citep{yan2025learningreasonoffpolicyguidance} incorporates off-policy reasoning traces into RL optimization. These paradigms foreground a fundamental scheduling question: when should updates draw from static demonstrations versus freshly sampled on-policy rollouts to maximize stability, sample efficiency, and capability retention?

\subsubsection{Cross-Stage Data Reutilization}
As highlighted in Section~\ref{sec:Strategy}, similar underlying corpora are frequently reformatted across training stages. Systematic cross-stage reuse, such as incorporating curated instruction data into pretraining~\citep{allenzhu2024physicslanguagemodels31} to seed structured skills early or repurposing high-quality RL preference winners as SFT demonstrations~\citep{bai2022constitutionalaiharmlessnessai}, can amortize collection costs when transformation overhead and stage-specific supervision requirements are balanced.

\subsubsection{Data Unlearning}
Machine unlearning seeks to remove the influence of sensitive, copyrighted, or outdated training examples without retraining from scratch~\citep{shumailov2024ununlearning}. Achieving reliable, verifiable unlearning remains an open challenge~\citep{yao2024large}, requiring evaluation across forgetting completeness, retained general utility, privacy leakage, and resistance to extraction or rapid relearning.

\subsubsection{Adaptive Test-Time Strategies}
Section~\ref{sec:Test-Time} reviews consistency aggregation, retrieval augmentation, and verifier-guided search as inference-time reliability mechanisms. Emerging work moves toward confidence-guided adaptive compute allocation: CarBoN~\citep{tang2025carboncalibratedbestofnsampling} improves Best-of-$N$ efficiency via calibrated logits and temperature scaling, while Confidence-Informed Self-Consistency~\citep{Taubenfeld_2025} prioritizes high-confidence reasoning paths to reduce sampling overhead without sacrificing accuracy. Addressing confidence miscalibration under distribution shift and bounding the latency of iterative retrieval and verification remain key open problems.

\section{Conclusion}

This survey provides an operational decomposition of the data-centric LLM lifecycle across three tiers: \emph{Data Substrates}, \emph{Data Creation and Selection}, and \emph{Data Ingestion Strategies}. By distinguishing what data resources or environments exist, how retained examples are constructed or filtered, and when and how information is consumed, the framework unifies data decisions across pretraining, post-training, and inference, clarifying recurring boundary cases such as dataset filtering versus batch sampling and retrieval-assisted data construction versus query-time retrieval.

Across the surveyed literature, four structural transitions stand out: data value is increasingly model-conditional rather than intrinsic; automated synthesis shifts human involvement from instance-level labeling to task specification and verification; executable environments expand data substrates from static logs to interactive data-producing systems; and data optimization extends beyond parameter training into adaptive inference-time retrieval and candidate selection. Together with the source-linked decision matrices, this framework provides a structured reference for comparing data interventions and designing end-to-end LLM data pipelines.

\section*{Limitations}

This survey synthesizes representative literature through June 2026, supplemented by selected studies released through December 2026, without attempting exhaustive coverage of all publications in the field.
Because many compound systems span multiple lifecycle tiers, tier assignments are non-exclusive, and the empirical trade-offs reported across studies depend on model scale, task distribution, verifier reliability, and compute budgets. Furthermore, industrial technical reports document selected engineering practices without controlled cross-family ablations, leaving direct causal comparisons across proprietary pipelines open. Finally, multimodal data lifecycles and the long-term dynamics of recursive synthetic training across multiple model generations remain under active investigation as new benchmarks and methods appear.

\section*{Funding Declaration}
{\sloppy
This work was supported in part by Guangdong S\&T Program (Grant No. 2026B0101100004), Guangdong Provincial Key Laboratory of Artificial General Intelligence and Large Models (Grant No. 2026B1212010005), and Shenzhen Science and Technology Program (Grant No. KQTD2024072910215406). We also thank the organizers of the ACL 2025 tutorial on Synthetic Data in the Era of LLMs for valuable insights.
\par}

\bibliographystyle{ACM-Reference-Format}
\setlength{\bibsep}{0pt plus 0.2ex}
\bibliography{bib_short}

\end{document}